\documentclass[10pt,letterpaper]{wam}
\usepackage{pifont,array}
\usepackage{algcompatible}
\newcommand{\cmark}{\ding{51}}

\providecommand{\RETURN}{\STATE \textbf{return}\space}
\makeatletter
\newcounter{algorithm}
\newcommand{\fps@algorithm}{tbp}
\newcommand{\ftype@algorithm}{4}
\newcommand{\ext@algorithm}{loa}
\newcommand{\algorithmname}{Algorithm}
\newcommand{\fnum@algorithm}{\algorithmname~\thealgorithm}
\newenvironment{algorithm}{\@float{algorithm}}{\end@float}
\makeatother
\hypersetup{pdftitle={Wander-VAG: Unified Video-Action-Geometry World Modeling for Causal Panoramic Exploration},
  pdfauthor={Dongli Wu, Yinrui Ren, Jing OU, Hongye Hou, Tongyan Hua, Xiaobao Wei, Zhuoxiao Li, Wufan Zhao},hypertexnames=false}
\title{Wander-VAG: Unified Video-Action-Geometry World Modeling for Causal Panoramic Exploration}
\author[1]{Dongli Wu}
\author[1]{Yinrui Ren}
\author[1]{Jing OU}
\author[1]{Hongye Hou}
\author[1]{Tongyan Hua}
\author[2]{Xiaobao Wei}
\author[1]{Zhuoxiao Li}
\author[1]{Wufan Zhao}
\affiliation[1]{The Hong Kong University of Science and Technology (Guangzhou)}
\affiliation[2]{Peking University}
\abstract{
Panoramic exploration predicts future 360-degree observations as the
camera moves through a scene. It requires appearance, motion, and structure
to remain coherent over the equirectangular projection (ERP) sphere.
Existing panoramic generators treat camera trajectories as external
controls, predicting the visual consequence of prescribed motion without
generating motion as part of the evolving history.
Although World Action Models jointly generate observations and actions, their perspective-oriented action representations do not explicitly establish spatial correspondence with the periodic spherical topology of
ERP observations, while geometry commonly remains an auxiliary output rather than a persistent state.
We therefore formulate each generated segment as a joint
\emph{video--action--geometry} transition state whose components share the ERP sphere as a common spatial manifold and are propagated across predictions.
To realize this formulation, we propose \textbf{Wander-VAG}, a triple-flow Mixture-of-Transformers with separate state representations, Transformer experts, and flow heads coupled by Causal Mixture Attention.
An ERP-aligned action representation and ERP-aware RoPE establish a shared spherical reference for cross-state interaction, while a depth-centric geometry state carries scene structure across transitions.
Masked-action training further enables motion recovery when an external action is unavailable, supporting both controlled and action-free rollout.
Experiments show that Wander-VAG reduces generation FVD by $16.6\%$,
action-recovery error by $33.3\%$, and GT-guided rollout FVD by $26.6\%$
over the strongest competing methods.
}

\begin{document}
\maketitle
\section{Introduction}

Panoramic observations capture all viewing directions around an observer, providing continuous spatial context beyond the limited field of view of perspective cameras~\cite{ou2026holo360d,savva2019habitat}.
In the equirectangular projection (ERP) panorama, this spherical field is mapped onto a planar image with horizontal periodicity and latitude-dependent distortion~\cite{coors2018spherenet,lee2019spherephd,yuan2026vggt}.
This complete spatial coverage makes panoramas a natural interface for generative exploration, where future observations evolve consistently with camera motion and the underlying scene structure.

Recent panoramic generation methods organize this process around camera trajectories, enabling trajectory-guided synthesis, long-horizon wandering, and interactive scene traversal~\cite{zhang2025worldprompter,wimbauer2026stepper,jiang2026panoworld2, jia2026panoworld, tan2026imagine360}.
Most take an externally specified trajectory as input and generate how the panorama evolves along it~\cite{wang2026panoworld,yang2025matrix3d,liu2026omniroam}.
Although this interface provides direct controllability, the trajectory remains external to the generated state.
The model predicts the visual consequence of prescribed motion, but neither recovers motion from observations nor propagates it for subsequent exploration.

\begin{figure}[tbp]
    \centering
    \includegraphics[width=.78\linewidth]{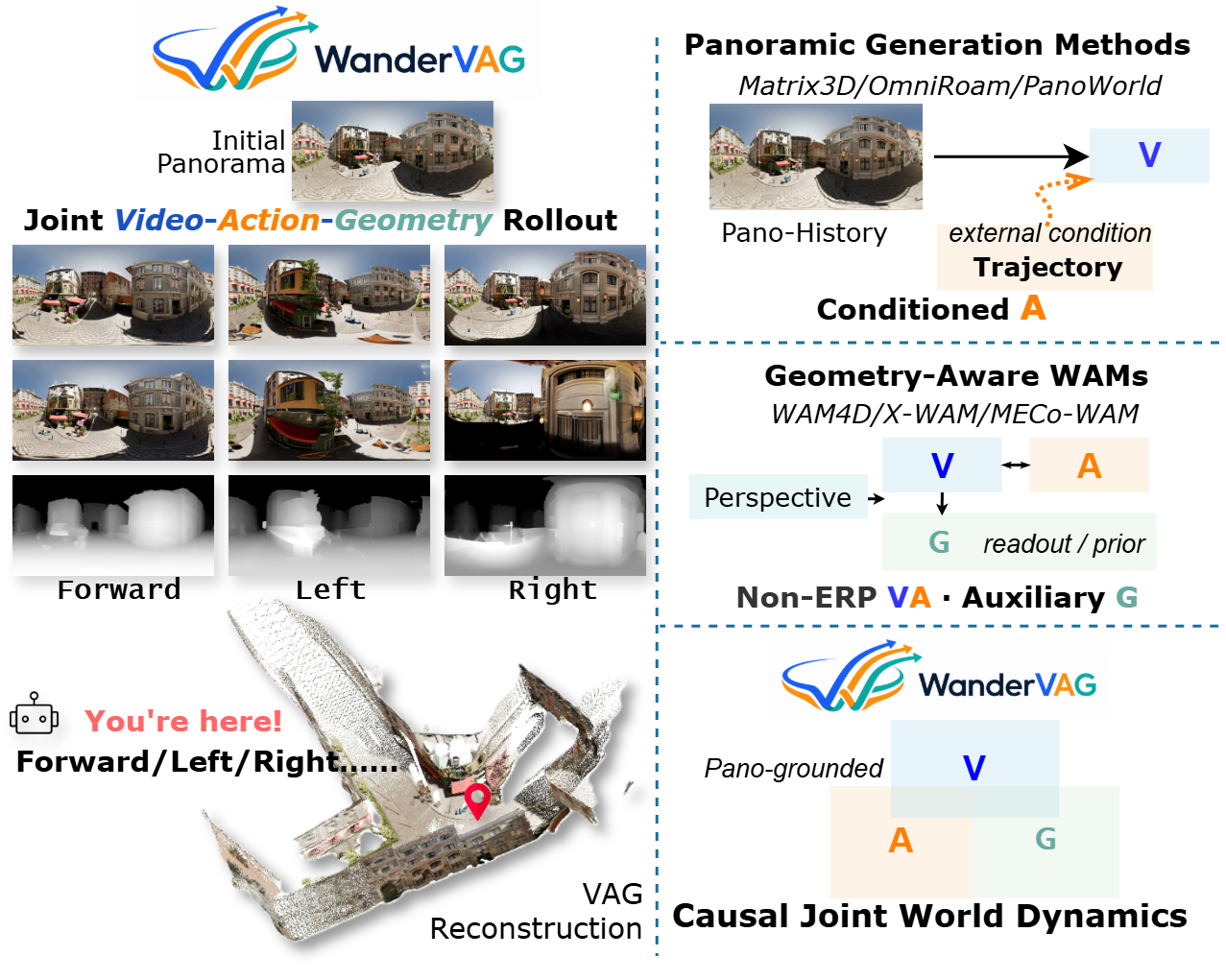}
    \caption{
        Overview of \textbf{Wander-VAG}.
        Starting from an ERP panorama, the model jointly generates video, action, and geometry states and carries them forward for continued exploration.
        The action state places camera motion in panoramic coordinates, while the geometry state records the scene structure associated with the generated observation.
    }
    \label{fig:teaser}
\end{figure}

World Action Models (WAMs) bring action into the generated history by jointly predicting future observations and actions~\cite{li2026lingbot-va,chen2026abot,tian2026starry}.
Existing WAMs, however, are designed around perspective observations and robot-control interfaces~\cite{zhen2026actionimages,li2026lingbot-va}.
Their action representations do not explicitly establish the spatial correspondence between camera motion and the periodic spherical topology of ERP observations.
This correspondence also depends on scene geometry, since camera translation induces depth-dependent parallax, occlusion, and visibility changes.
Although recent WAMs introduce depth branches or geometric experts~\cite{guo2026unified,li2026wam4d,zhang2026learning}, geometry is often used as an auxiliary prediction or intermediate representation rather than a propagated state.
Without carrying scene structure forward, geometric errors can accumulate over long rollouts~\cite{shen2026lyra,sun2026vggt}.

Our key insight is that panoramic exploration should evolve a joint transition state rather than propagate appearance alone.
Video records what is observed, action describes how the viewpoint changes, and geometry maintains the structure governing the resulting parallax and visibility changes.
Because the three states describe the same physical transition, their spatial representations should share the ERP sphere as a common manifold.
Carrying this coupled state forward allows each prediction to continue from the preceding transition rather than from its visual output alone.

Therefore, we introduce \textbf{Wander-VAG}, a Video--Action--Geometry world model for panoramic exploration, as shown in Fig.~\ref{fig:teaser}.
Its Triple-Flow Mixture-of-Transformers assigns each state its own representation, Transformer expert, and flow head.
Causal Mixture Attention exchanges information among the three branches while respecting temporal order.
Since CMA exchanges spatial information across the three branches, Wander-VAG establishes the ERP sphere as their shared spatial reference.
The action representation combines interpretable movement attributes with an ERP-aligned target heatmap, while ERP-aware RoPE encodes video and geometry tokens with consistent periodic longitude- and latitude-dependent geometry.
Masking supplied actions during training enables motion recovery from the available states.
At inference, the model either follows a supplied action or generates it jointly with video and geometry, and appends the resulting VAG states to the rollout history.

Our contributions are summarized as follows:

\begin{itemize}

\item We formulate panoramic exploration as causal joint generation and propagation of \emph{video}, \emph{action}, and \emph{geometry}, bringing motion and structure into the generated state.

\item We propose \textbf{Wander-VAG}, a triple-flow Mixture-of-Transformers with state-specific representations, experts, and flow heads coupled by Causal Mixture Attention.

\item We build a shared spherical reference for VAG interaction. It grounds action on the ERP grid and encodes video and geometry with ERP-aware RoPE to preserve topological correspondence across states.

\item Experiments show that Wander-VAG reduces generation FVD by $16.6\%$,
action-recovery error by $33.3\%$, and GT-guided rollout FVD by $26.6\%$
over the strongest competing methods.

\end{itemize}

\section{Related Work}

\noindent\textbf{Panoramic Video Generation.}
Panoramic video generation has progressed from open-ended synthesis toward controllable world exploration.
Early text- or image-conditioned methods focus on generating visually coherent panoramas, addressing ERP boundary continuity, wide-field content synthesis, and temporal consistency through panorama-aware architectures and denoising strategies~\cite{zhang2025panodit,liu2025dynamicscaler,xing2025tip4gen,yi2025videopanda,zhang2025worldprompter}.
More recent methods incorporate camera poses, trajectories, or scene-level spatial constraints to support controllable navigation and consistent world expansion~\cite{yang2025matrix3d,liu2026omniroam,team2026hy-world2.0,jiang2026panoworld2}.
These approaches substantially improve panoramic synthesis and camera-guided exploration, but motion is still provided primarily as an external control, while geometry is often introduced as an additional constraint or reconstruction objective.
Wander-VAG instead models panoramic video, omni-action, and scene geometry as jointly generated states of a panoramic transition.

\noindent\textbf{World Action Models.}
World Action Models (WAMs) couple future-world prediction with action generation, allowing visual dynamics to inform embodied control beyond direct vision-to-action mapping.
Shared-backbone methods jointly represent or denoise video and action within a unified generative model~\cite{zhen2026actionimages,ye2026world,chen2026abot}, while Mixture-of-Transformers methods retain modality-specific computation through interacting experts~\cite{bi2026motus,li2026lingbot-va,li2026wam4d}.
LingBot-VA introduces causal video--action generation~\cite{li2026lingbot-va}, while WAM4D incorporates geometric priors through training-time spatial registers~\cite{li2026wam4d,guo2026unified}.
Most WAMs target perspective robot control, while OmniNWM~\cite{li2025omninwm} extends trajectory-conditioned world modeling to panoramic driving by jointly forecasting RGB, semantics, depth, and occupancy from panoramic Pl\"ucker ray maps.
Its future motion, however, is still supplied by an external trajectory or planner.
Wander-VAG instead generates action and geometry as persistent states with dedicated flow dynamics, allowing the model to recover motion from its evolving context and continue panoramic exploration without future trajectory inputs.

\section{Method}
\label{sec:method}

\subsection{Overview}
\label{sec:method-overview}

\begin{figure}[tbp]
    \centering
    \includegraphics[width=\linewidth]{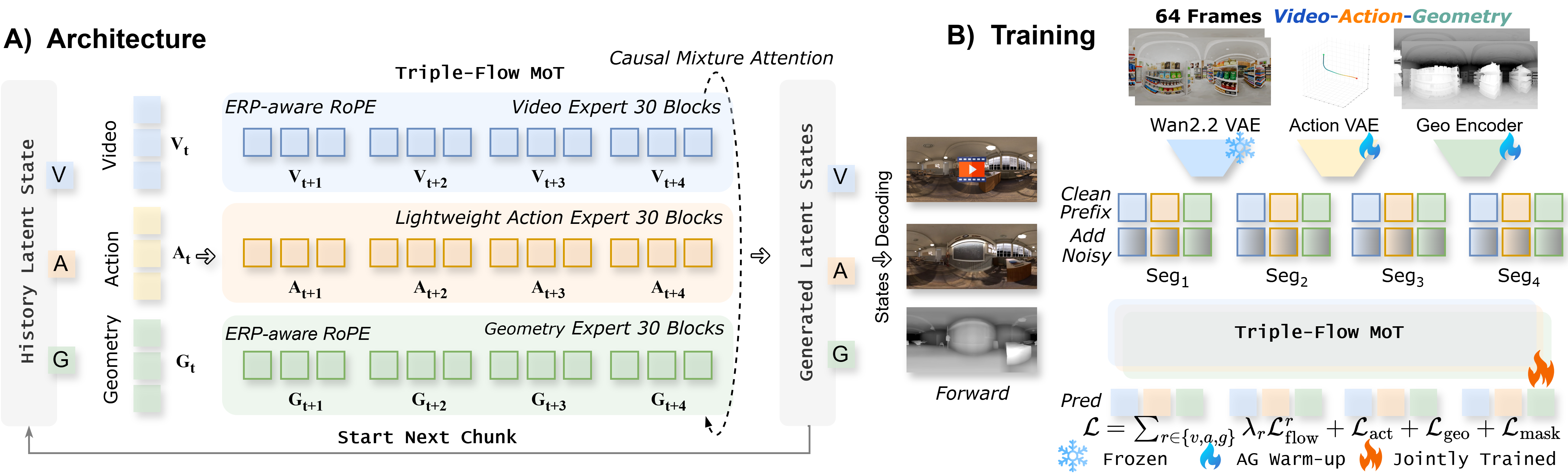}
\caption{
    Overview of Wander-VAG.
    \textbf{(A)} The Triple-Flow MoT generates four temporally ordered
    VAG transition states. CMA couples the three experts under causal
    visibility, while the action heatmap and ERP-aware RoPE establish a
    shared panoramic reference across the three states. The generated
    states are decoded for output and carried into the next rollout.
    \textbf{(B)} Each 64-frame sequence is divided into four 16-frame
    segments to model cross-segment evolution within a manageable memory
    budget. The Action VAE and Geo Encoder are warmed up before joint
    optimization with the Triple-Flow MoT.
}
    \label{fig:pipeline}
\end{figure}

Wander-VAG represents each panoramic transition as three aligned latent
states:
\begin{equation}
    \mathcal{S}_{t}
    =
    \left(
        V_{t},
        A_{t},
        G_{t}
    \right),
\end{equation}
where $V_t$, $A_t$, and $G_t$ denote the video, action, and geometry states, respectively, corresponding to panoramic appearance, camera motion, and scene geometry within the same transition.
Due to the memory cost of three-stream denoising, we group four 16-frame
segments into a 64-frame horizon.
Their joint processing learns continuity across segments and supports VAG
state propagation across successive MoT calls for open-loop exploration.

Fig.~\ref{fig:pipeline} shows the architecture and training procedure.
The Wan2.2 VAE, Action VAE, and Geo Encoder map video, action, and geometry into their latent representations.
A \emph{Triple-Flow Mixture-of-Transformers} (MoT) generates these states through three parallel branches, each with its own Transformer expert and flow head.
\emph{Causal Mixture Attention} (CMA) exchanges information only among causally visible tokens.
The ERP-aligned action heatmap and ERP-aware RoPE for video and geometry place the three states in a shared panoramic reference.

The initial panorama provides the first visual history.
A supplied action can guide the transition; when it is absent, action is
recovered and generated together with video and geometry.
No initial geometry is required during inference.
The resulting VAG states are appended to the history and support subsequent
generation without future observations or trajectories.
Section~\ref{sec:method-state} introduces the three state
representations;
Sections~\ref{sec:method-mot} and~\ref{sec:method-cma}
describe their joint generation;
Section~\ref{sec:method-rope} presents
ERP-aware RoPE;
and Section~\ref{sec:method-training} details training and rollout. More details are in the appendix.

\subsection{Coupled Video--Action--Geometry States}
\label{sec:method-state}

Each panoramic transition couples three temporally aligned states:
video records panoramic appearance, action describes camera motion, and geometry maintains the scene structure governing parallax, occlusion, and visibility changes.
Throughout this section, $V_t$, $A_t$, and $G_t$ denote their corresponding latent representations.

\paragraph{Panoramic video state.}
Let $\mathbf{x}_t$ be a 16-frame ERP video segment and
$\mathcal{E}_V$ the frozen video VAE of Wan2.2~\cite{wan2025wan}. The video
state is
\begin{equation}
    V_t
    =
    \mathcal{E}_V(\mathbf{x}_t).
\end{equation}
The initial panorama or preceding generated segment provides the clean visual history, while the target video state is generated through flow matching. So the same video branch supports both initial generation and temporal continuation.

\paragraph{ERP-grounded action state.}
A numerical camera trajectory specifies global motion but does not establish its spatial correspondence with the ERP visual field.
We represent each action using a four-dimensional global motion vector $\mathbf{a}^{\mathrm{glo}}_t$ and an ERP-aligned target heatmap
$\mathbf{a}^{\mathrm{spa}}_t$. The motion vector records local rotation, forward displacement, lateral displacement, and motion magnitude. The heatmap locates the target direction on a low-resolution ERP grid.

A dedicated Action VAE $\mathcal{E}_A$ encodes these components into the action state and
decodes $\mathcal{D}_A$ a generated state back to interpretable motion:
\begin{equation}
    A_t
    =
    \mathcal{E}_A
    \left(
        \mathbf{a}^{\mathrm{glo}}_t,
        \mathbf{a}^{\mathrm{spa}}_t
    \right),
\end{equation}
\begin{equation}
    \left(
        \widehat{\mathbf{a}}^{\mathrm{glo}}_t,
        \widehat{\mathbf{a}}^{\mathrm{spa}}_t
    \right)
    =
    \mathcal{D}_A(\widehat{A}_t).
\end{equation}
The resulting state retains interpretable motion attributes while grounding their spatial effect in the panoramic field.
Through CMA, this ERP-grounded action state interacts with the video and geometry states during joint generation.

\paragraph{Depth-centric geometry state.}
Appearance alone does not explicitly retain the scene structure needed to
interpret motion-induced parallax, occlusion, and newly visible regions.
Given depth $\mathbf{d}_t$ and validity mask $\mathbf{q}_t$, the Geo Encoder $\mathcal{E}_G$
constructs the geometry state as
\begin{equation}
    G_t
    =
    \mathcal{E}_G
    \left(
        \mathbf{q}_t
        \odot
        \log\!\left(
            \max(\mathbf{d}_t,\epsilon)
        \right)
    \right).
\end{equation}
A geometry decoder $\mathcal{D}_G$ recovers the predicted depth field:
\begin{equation}
    \widehat{\mathbf{d}}_t
    =
    \mathcal{D}_G(\widehat{G}_t).
\end{equation}
During training, depth comes from aligned rendering or paired measurements
when available, and from frozen PaGeR pseudo-depth otherwise
~\cite{bozic2026unified}. Invalid regions are excluded from supervision.
Unlike post-hoc depth prediction, $G_t$ participates in the joint flow
dynamics and is carried forward with video and action. Before the next
transition, the previous geometry state is aligned to the new viewpoint
using the generated camera motion, allowing overlapping structure to be
reused and updated. It therefore provides persistent structural context for
both the current visual transition and subsequent exploration.

\subsection{Triple-Flow VAG Mixture-of-Transformers}
\label{sec:method-mot}

Video, action, and geometry follow different generative dynamics.
Wander-VAG preserves these differences through three parallel flow
branches, each comprising an input projection, a 30-block Transformer
expert, and a flow head.
The Wan2.2 Transformer initializes the video expert, while the action and
geometry experts learn the dynamics of their corresponding states.
Because the action latent is compact, its lightweight expert retains the same 30-block depth for layer-wise interaction but uses a reduced hidden width and FFN capacity.
CMA connects the three experts at every block without sharing their
Transformer parameters.

The state encoders and decoders operate outside the MoT: they translate
between raw video, action, or depth and the latent states $V$, $A$, and $G$.
Inside the MoT, input projections convert these states into tokens,
Transformer experts update the tokens, and the three flow heads predict
their denoising directions.

\paragraph{State tokenization.}
For branch $X\in\{V,A,G\}$, $X_{\mathrm{hist}}$ denotes its clean history,
and $X_{t+1:t+4,s}$ denotes four target states corrupted at flow timestep
$s$. The history and targets are mapped by separate input projections,
$\mathcal{P}^X_{\mathrm{hist}}$ and
$\mathcal{P}^X_{\mathrm{noisy}}$, and concatenated into the initial token
sequence:
\begin{equation}
    T^X_0
    =
    \left[
        \mathcal{P}^X_{\mathrm{hist}}(X_{\mathrm{hist}})
        \,\middle|\,
        \mathcal{P}^X_{\mathrm{noisy}}(X_{t+1:t+4,s})
    \right],
\end{equation}
where $T^X_0$ is the input to expert $X$. If an action is supplied, its
Action-VAE latent is also projected into the action sequence as a clean
token. Each token is tagged by its segment, state type, and role, which
jointly determine its visibility under CMA.

\paragraph{Joint interaction.}
At each Transformer block, the three experts independently obtain their
query, key, and value features. CMA concatenates these features, applies the
causal visibility mask, and then returns the mixed features to the
corresponding experts. Consequently, the experts retain separate parameters
while exchanging information throughout the network.

The video branch inherits the frozen text pathway from Wan2.2, which is
omitted from the notation because text is not the focus of the joint state
modeling.

\paragraph{Flow prediction.}
After the final Transformer block, the three flow heads predict
\begin{equation}
    \widehat{u}^{V}_{t+1:t+4,s}
    =
    \mathcal{O}_V(T^V_L),
    \qquad
    \widehat{u}^{A}_{t+1:t+4,s}
    =
    \mathcal{O}_A(T^A_L),
\end{equation}
\begin{equation}
    \widehat{u}^{G}_{t+1:t+4,s}
    =
    \mathcal{O}_G(T^G_L),
\end{equation}
where $\mathcal{O}_V$, $\mathcal{O}_A$, and $\mathcal{O}_G$ are the three
flow heads. Their predictions are passed to separate flow schedulers to
update the video, action, and geometry states. This preserves their
different denoising dynamics while allowing them to describe the same
panoramic transition.

\subsection{Causal Mixture Attention}
\label{sec:method-cma}

\begin{figure}[tbp]
    \centering
    \includegraphics[width=.76\linewidth]{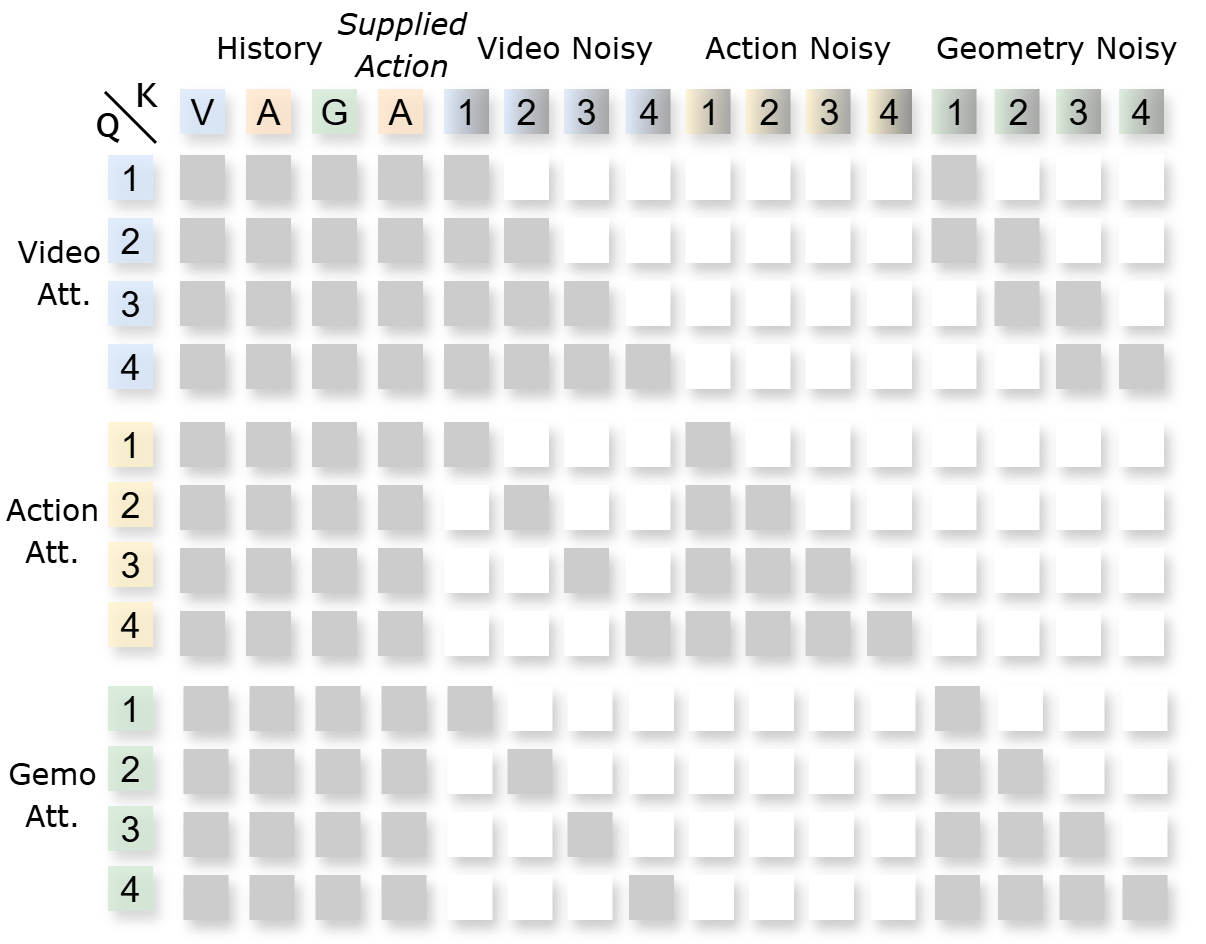}
    \caption{
        Causal Mixture Attention.
        Columns denote available keys and rows denote noisy video, action,
        and geometry queries across four 16-frame segments. Gray cells are
        visible and white cells are masked. All queries access the VAG
        history and supplied action; same-state attention is causal, while
        cross-state interaction follows temporal alignment.
    }
    \label{fig:cma}
\end{figure}

The three experts preserve state-specific computation, while CMA determines
which information they may exchange. Fig.~\ref{fig:cma} visualizes the
attention mask used at every Transformer block. Gray cells denote visible
connections and white cells denote masked connections.

All noisy states can attend to causally available history states and the supplied
action. Within each branch, segment $i$ can attend to its own state and
earlier segments, but not future segments. Action and geometry at segment
$i$ read the aligned video state $V_i$. Video additionally receives geometry
from the current and immediately preceding segment. Direct interaction
between noisy action and geometry states is blocked, preventing unrestricted
cross-state mixing.

Let $M_{\mathrm{CMA}}$ be the resulting additive mask, with zero for visible
connections and $-\infty$ for masked connections. CMA computes
\begin{equation}
    T^{\mathrm{mix}}_{\ell}
    =
    \operatorname{Softmax}
    \left(
        \frac{
            Q_{\ell}K_{\ell}^{\top}
        }{\sqrt{d}}
        +
        M_{\mathrm{CMA}}
    \right)
    U_{\ell},
\end{equation}
where $Q_{\ell}$, $K_{\ell}$, and $U_{\ell}$ concatenate the query, key, and
value features from the three experts. The mixed result is separated by
state type and returned to the corresponding expert.

Causality is enforced across the four temporal segments and across repeated
rollout horizons. The current segment can use existing history but cannot
access future segments. CMA therefore retains structured VAG interaction
without breaking temporal order.

\subsection{ERP-Aware Rotary Position Encoding}
\label{sec:method-rope}

Standard RoPE treats ERP tokens as samples on a planar grid, ignoring the
horizontal periodicity and latitude-dependent sampling of panoramas.
Previous work adapts rotary encoding to panoramic topology through
coordinate rolling and spherical phases
~\cite{xu2026eagle,hirschorn2026spherope}. Following this direction, we
modify the horizontal phases of video and geometry tokens while retaining
the pretrained temporal and vertical phases.

For a token at row $h$ and column $w$ on an $H\times W$ ERP grid, its
latitude and longitude are
\begin{equation}
    \theta
    =
    \frac{h}{H-1}\pi-\frac{\pi}{2},
    \qquad
    \phi
    =
    \frac{2\pi w}{W}-\pi.
\end{equation}
They are mapped to horizontal spherical coordinates:
\begin{equation}
    x
    =
    R\cos\theta\cos\phi,
    \qquad
    y
    =
    R\cos\theta\sin\phi.
\end{equation}
For each horizontal frequency, we select either a periodic longitude
harmonic or a spherical-coordinate phase according to harmonic
compatibility. Compatible frequencies preserve continuity across the ERP
boundary, while the remaining frequencies use $(x,y)$ to capture
latitude-dependent geometry.

ERP-aware RoPE is applied to video and geometry at every attention block.
The action branch does not reuse this encoding: its ERP-aligned heatmap already places motion on the same panoramic grid. \
The complete frequency construction is provided in appendix.

\subsection{Joint Training and Open-Loop Rollout}
\label{sec:method-training}

\paragraph{Four-segment training.}
To model cross-transition dependencies without recursively backpropagating through long rollouts, each 64-frame training sequence is divided into four ordered 16-frame segments.
Their video, action, and geometry states are encoded as
\begin{equation}
    \left\{
        (V_{t+i},A_{t+i},G_{t+i})
    \right\}_{i=1}^{4}.
\end{equation}
The four segments are processed jointly in one MoT forward pass. They are not produced through four recursive model calls during training. Reference VAG states provide the prediction targets, while the available history remains clean.

For state $X\in\{V,A,G\}$, Gaussian noise $\epsilon^X$ and noise level
$\sigma^X_s$ produce
\begin{equation}
    X_{t+i,s}
    =
    (1-\sigma^X_s)X_{t+i}
    +
    \sigma^X_s\epsilon^X_{t+i},
\end{equation}
with flow target
\begin{equation}
    u^{X,\star}_{t+i,s}
    =
    \epsilon^X_{t+i}
    -
    X_{t+i}.
\end{equation}
The joint flow objective is
\begin{equation}
    \mathcal{L}_{\mathrm{flow}}
    =
    \sum_{X\in\{V,A,G\}}
    \sum_{i=1}^{4}
    \left\|
        \widehat{u}^{X}_{t+i,s}
        -
        u^{X,\star}_{t+i,s}
    \right\|_2^2.
\end{equation}
The video loss excludes the clean history, while geometry supervision is
restricted to valid depth regions.

\paragraph{Decoded state supervision.}
Flow matching trains the three generative processes, but the action and
geometry states must also retain their physical meaning. We decode the
action state and supervise its motion vector and ERP target heatmap with
$\mathcal{L}_{\mathrm{act}}$. The decoded depth is supervised under the
validity mask with $\mathcal{L}_{\mathrm{geo}}$.

To enable action recovery, a supplied action is randomly replaced by a null
code during training. The action branch must then recover the action state
from the available video, geometry, and history. This produces the masked
action objective $\mathcal{L}_{\mathrm{mask}}$. The complete objective is
\begin{equation}
    \mathcal{L}
    =
    \mathcal{L}_{\mathrm{flow}}
    +
    \mathcal{L}_{\mathrm{act}}
    +
    \lambda_{\mathrm{geo}}
    \mathcal{L}_{\mathrm{geo}}
    +
    \lambda_{\mathrm{mask}}
    \mathcal{L}_{\mathrm{mask}}.
\end{equation}
The decoded objectives and scheduler weights are detailed in
appendix.

\paragraph{Progressive optimization.}
Directly coupling newly initialized action and geometry modules with the
pretrained video expert can disturb its visual prior. We therefore first
warm up the Action VAE, Geo Encoder, their projections, and their flow
branches. We then jointly optimize the Triple-Flow MoT while progressively
unfreezing the video expert. History training and masked-action recovery are
introduced after the three state representations have stabilized.

\paragraph{Open-loop rollout.}
At inference, the initial panorama initializes the video history.
When an external action is available, the Action VAE encodes it for the
action branch; otherwise, a null code triggers action recovery from the
available VAG history.

Each sampling call jointly generates four consecutive transition states:
\begin{equation}
    \widehat{\mathcal{S}}_{t+1:t+4}
    =
    \left\{
        \left(
            \widehat{V}_{t+i},
            \widehat{A}_{t+i},
            \widehat{G}_{t+i}
        \right)
    \right\}_{i=1}^{4}.
\end{equation}
These latent states become the history for the next sampling call:
video provides visual context, action records the generated camera motion,
and geometry preserves the associated scene structure.
Repeating this process enables open-loop exploration without future
observations or trajectories.

For reconstruction, we follow Holo360D~\cite{ou2026holo360d} by
decomposing the generated panoramas into eight horizontal perspective views
and processing them with a $\pi^3$~\cite{wang2025pi} fine-tuned under depth supervision.
Our decoded depth further refines the predicted point maps.
Additional rollout and reconstruction details are provided in appendix.

\section{Experiments}
\label{sec:experiments}

We evaluate whether Wander-VAG (1) generates faithful panoramic
transitions, (2) recovers and controls camera motion through its action state, (3) predicts and propagates useful geometric states, and (4) remains stable during open-loop rollout. We further
isolate the contributions of joint VAG generation, causal interaction,
and panoramic representations.

\subsection{Experimental Setup}
\label{sec:exp_setup}

\paragraph{Datasets.}
For synthetic supervision, we render panoramic trajectories from InteriorGS~\cite{miao2025towards} and OB3D~\cite{ito2025ob3d}, which provide aligned RGB and depth annotations.
For large-scale appearance diversity, we use 360-1M~\cite{wallingford2024image} panoramic videos processed with PanFlow~\cite{zhang2026panflow}; since these videos lack depth annotations, we obtain pseudo-depth from a frozen PaGeR~\cite{bozic2026unified} model.
We further include self-captured panoramic sequences with paired depth for real-world supervision.
Video generation is evaluated on held-out InteriorGS scenes and the 150-clip PanoGeo suite from PanoWorld~\cite{jiang2026panoworld2}.

\paragraph{Baselines.}
We compare with Imagine360~\cite{tan2026imagine360},
Matrix-3D~\cite{yang2025matrix3d}, OmniRoam~\cite{liu2026omniroam}, and
PanoWorld~\cite{jiang2026panoworld2}. Imagine360 and PanoWorld are included
in correspondence-free comparisons, while paired metrics are reported only
for methods supporting the same trajectory-conditioned protocol. For action
recovery, we additionally adapt LingBot-VA~\cite{li2026lingbot-va} to ERP
observations and our action representation.

\paragraph{Metrics.}
FID, FVD, and FAED measure frame-, video-, and feature-level distribution
quality; FID$_{\rm p/e}$ evaluates polar/equatorial regions. NIQE and
Q-Align~\cite{wu2023q} measure no-reference quality, with
QA$_{\rm q/a}$ denoting quality/aesthetics. SSIM, LPIPS, and windowed PSNR
measure paired fidelity. We evaluate action by motion-vector MAE, yaw, and
target-direction errors; geometry by AbsRel, RMSE, and $\delta_1$; and
closed- and open-loop stability by Loop Consistency, FVD, and cross-chunk
error growth.

\paragraph{Implementation details.}
We initialize the video expert from
Wan2.2-TI2V-5B~\cite{wan2025wan} and introduce separate 30-block DiT
experts for action and geometry. The lightweight action expert uses a hidden
dimension of 1024 and an FFN dimension of 4096. Training uses four
consecutive 16-frame ERP segments at $960\times480$ resolution. The action
state contains four motion attributes and an $8\times16$ target heatmap,
while the geometry state represents depth. We pretrain the action and
geometry streams for 20k steps and jointly train all streams for another
50k steps using AdamW, a learning rate of $5\times10^{-5}$, and FSDP on
eight NVIDIA A800 GPUs. Inference uses 50 flow-matching steps. Further
details, protocol, and experiments are provided in the appendix.

\subsection{Panoramic Video Generation}
\label{sec:exp_transition}

We evaluate 64-frame ERP generation from the same source observation.
Outputs are uniformly sampled to 64 frames when their native lengths differ.
Trajectory-conditioned methods~\cite{yang2025matrix3d,liu2026omniroam}
also receive the same ground-truth trajectory.

\paragraph{Visual quality.}
Tab.~\ref{tab:transition_visual_quality} shows that Wander-VAG improves both global and ERP-specific quality. The large FID$_{\rm p}$ gain supports the effectiveness of ERP-aware modeling near the poles, while lower FVD and FAED indicate improved temporal and structural coherence.

\begin{table}[tbp]
    \centering
    \small
    \setlength{\tabcolsep}{4pt}
    \resizebox{\ifdim\width>\linewidth\linewidth\else\width\fi}{!}{
    \begin{tabular}{lcccccccc}
        \toprule
        & \multicolumn{5}{c}{Distributional Quality}
        & \multicolumn{3}{c}{Perceptual Quality} \\
        \cmidrule(lr){2-6}
        \cmidrule(lr){7-9}
        Method
        & FID$\downarrow$
        & FVD$\downarrow$
        & FID$_{\rm p}\downarrow$
        & FID$_{\rm e}\downarrow$
        & FAED$\downarrow$
        & NIQE$\downarrow$
        & QA$_{\rm q}\uparrow$
        & QA$_{\rm a}\uparrow$ \\
        \midrule
        Imagine360
        & 163.26 & 96.60 & 243.20 & 155.31
        & 3.83 & \textbf{2.88} & 3.74 & 3.51 \\
        Matrix-3D
        & 76.27 & 50.51 & 96.58 & 76.41
        & 2.99 & 5.56 & 2.77 & 2.29 \\
        OmniRoam
        & 77.23 & 32.79 & 126.59 & 79.46
        & 2.96 & 4.90 & 3.43 & 3.11 \\
        PanoWorld
        & 57.45 & 28.92 & 131.51 & 82.74
        & 2.68 & 3.49 & 3.76 & 3.09 \\
        \midrule
        Wander-VAG
        & \textbf{44.66}
        & \textbf{24.13}
        & \textbf{62.52}
        & \textbf{50.26}
        & \textbf{2.09}
        & 3.25
        & \textbf{3.78}
        & \textbf{3.68} \\
        \bottomrule
    \end{tabular}}
    \caption{
        Visual quality of 64-frame panoramic transitions.
    }
    \label{tab:transition_visual_quality}
\end{table}

\paragraph{Transition fidelity.}
Tab.~\ref{tab:transition_fidelity} shows that Wander-VAG better preserves trajectory-aligned transitions. Its larger late-window gain and higher loop consistency indicate that propagating action and geometry reduces long-term drift.

\begin{table}[tbp]
    \centering
    \small
    \setlength{\tabcolsep}{4pt}
    \resizebox{\ifdim\width>\linewidth\linewidth\else\width\fi}{!}{
    \begin{tabular}{lccccc}
        \toprule
        Method
        & SSIM$\uparrow$
        & LPIPS$\downarrow$
        & PSNR$'_{25}\uparrow$
        & PSNR$'_{55}\uparrow$
        & Loop Cons.$\uparrow$ \\
        \midrule
        Matrix-3D
        & 0.598 & 0.425 & 18.61 & 17.04 & 1.09 \\
        OmniRoam
        & 0.660 & 0.256 & 22.31 & 19.85 & 2.13 \\
        \midrule
        Wander-VAG
        & \textbf{0.690}
        & \textbf{0.218}
        & \textbf{23.55}
        & \textbf{21.42}
        & \textbf{2.31} \\
        \bottomrule
    \end{tabular}}
    \caption{
        Transition fidelity and loop consistency.
        PSNR$'_{25}$ and PSNR$'_{55}$ are averaged over frames
        20--25 and 50--55.
    }
    \label{tab:transition_fidelity}
\end{table}

\begin{figure}[tbp]
    \centering
    \includegraphics[width=\linewidth]{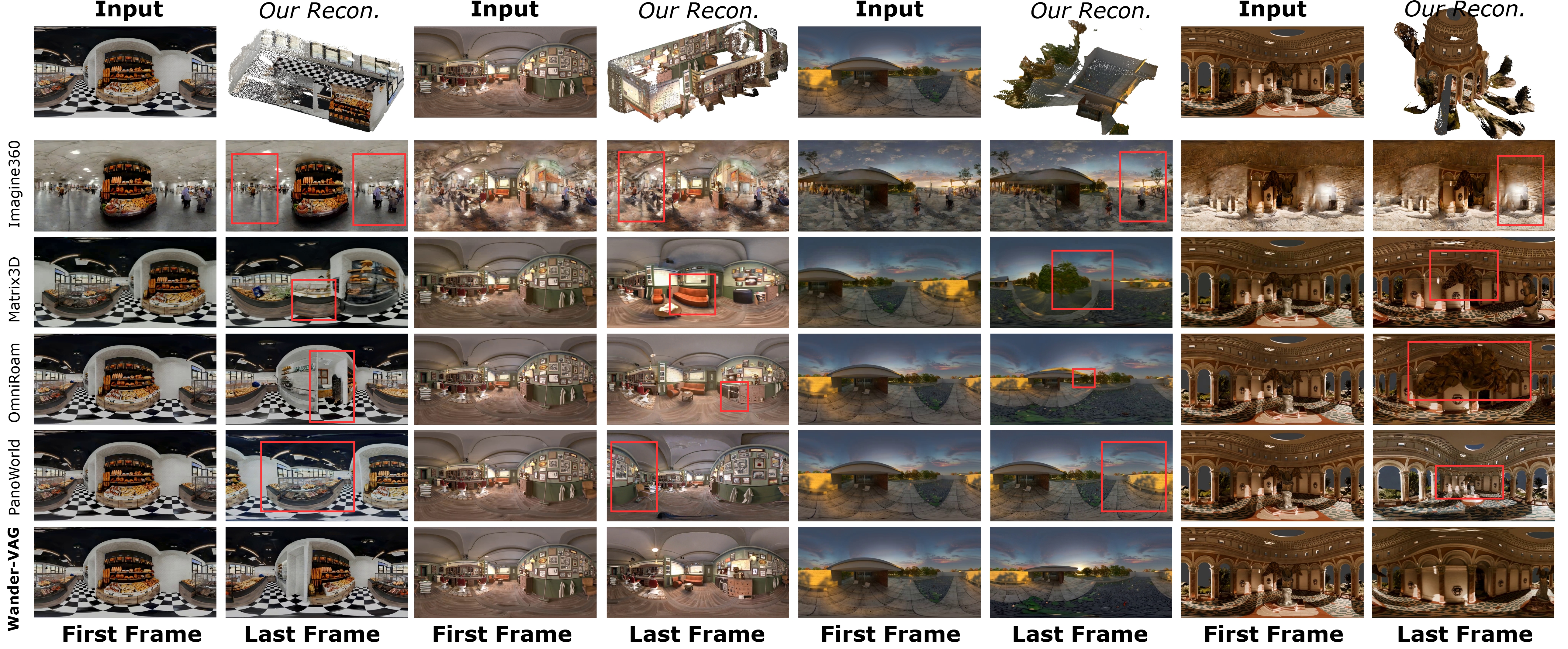}
    \caption{
        Qualitative panoramic generation and reconstruction.
        We compare the first and last generated ERP frames, with red boxes
        marking duplicated content, missing regions, and structural
        deformation. The reconstruction uses the video and geometry
        generated by Wander-VAG.
    }
    \label{fig:transition_comparison}
\end{figure}

\paragraph{Qualitative comparison.}
Fig.~\ref{fig:transition_comparison} shows that the baselines frequently duplicate structures or deform newly revealed regions during large viewpoint changes. Wander-VAG better preserves scene layout and object identity, while its reconstructed point clouds remain aligned with the generated appearance. This supports the quantitative finding that geometry contributes to transition coherence.

\subsection{Action Recovery and Controllability}
\label{sec:exp_action}

\begin{figure}[htbp]
    \centering
    \includegraphics[width=.90\linewidth]{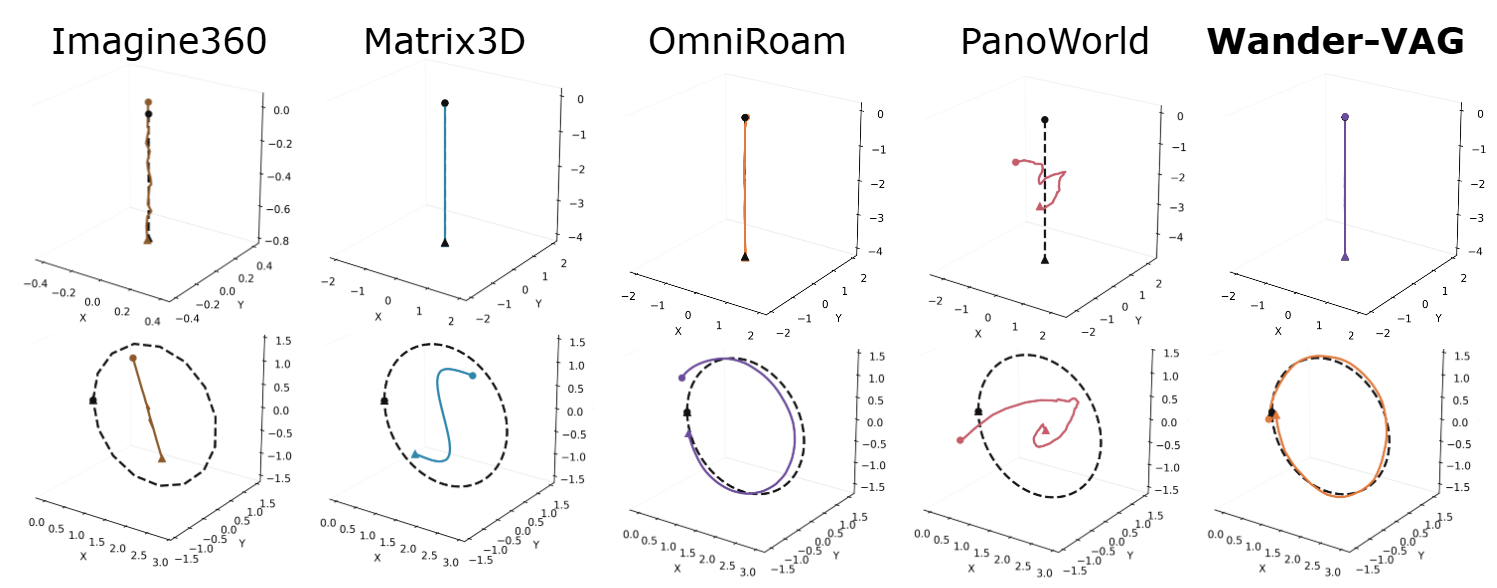}
    \caption{
        Trajectory controllability comparison.
        Colored curves show trajectories estimated by ViPE from
        generated videos, while black dashed curves show GT trajectories.
    }
    \label{fig:trajectory_comparison}
\end{figure}

We remove the supplied action and recover it from the VAG
history. For comparison, LingBot-VA is adapted to ERP observations and
trained with the same action representation and supervision. As shown in
Tab.~\ref{tab:action_recovery}, masked-action training is essential because
action denoising assumes an observed command.
Geometry further improves recovery by constraining motion through scene structure.
These metrics measure recovery accuracy against the recorded action, complemented by trajectory evaluation of the realized motion.

\begin{table}[tbp]
    \centering
    \small
    \setlength{\tabcolsep}{4pt}
    \resizebox{\ifdim\width>\linewidth\linewidth\else\width\fi}{!}{
    \begin{tabular}{lcccccc}
        \toprule
        Method
        & Mask
        & Geo.
        & A-MAE$\downarrow$
        & Yaw Err.($^\circ$)$\downarrow$
        & Goal Err.($^\circ$)$\downarrow$
        & LPIPS$\downarrow$ \\
        \midrule
        LingBot-VA-Adapted
        & \cmark & --
        & 0.18 & 14.26 & 21.73 & 0.24 \\
        \midrule
        Wander-VA
        & -- & --
        & 0.31 & 24.85 & 37.62 & 0.29 \\
        Wander-VA
        & \cmark & --
        & 0.15 & 11.92 & 18.47 & 0.22 \\
        Wander-VAG
        & -- & \cmark
        & 0.27 & 20.31 & 30.84 & 0.26 \\
        Wander-VAG
        & \cmark & \cmark
        & \textbf{0.12}
        & \textbf{9.48}
        & \textbf{13.76}
        & \textbf{0.21} \\
        \bottomrule
    \end{tabular}}
    \caption{
        Action recovery without external action.
        Mask and Geo.\ denote masked-action training and geometry modeling.
    }
    \label{tab:action_recovery}
\end{table}

\paragraph{Action controllability.}
Ground-truth action error alone cannot determine whether the generated video realizes
the predicted motion. We therefore estimate camera trajectories with
ViPE~\cite{huang2025vipe}. Fig.~\ref{fig:trajectory_comparison} shows that Wander-VAG better preserves direction and loop closure by temporally aligning actions with the generated
frames and jointly grounding them in appearance and geometry, thereby reducing
long-horizon drift.

\subsection{Geometry-State Prediction}
\label{sec:exp_geometry}

Tab.~\ref{tab:geometry_prediction} evaluates geometry accuracy and its
benefit to video--action prediction. Wander-VAG achieves more accurate depth estimation for generated videos. Its gains over Wander-VA further show that geometry improves video and action.

\begin{table}[tbp]
    \centering
    \small
    \setlength{\tabcolsep}{4pt}
    \resizebox{\ifdim\width>\linewidth\linewidth\else\width\fi}{!}{
    \begin{tabular}{lcccccc}
        \toprule
        & \multicolumn{3}{c}{Geometry Quality}
        & \multicolumn{3}{c}{Video--Action Quality} \\
        \cmidrule(lr){2-4}
        \cmidrule(lr){5-7}
        Method
        & AbsRel$\downarrow$
        & RMSE$\downarrow$
        & $\delta_1\uparrow$
        & LPIPS$\downarrow$
        & A-MAE$\downarrow$
        & Goal Err.$\downarrow$ \\
        \midrule
        Post-hoc PaGeR
        & 0.157 & 0.844 & 0.770
        & -- & -- & -- \\
        Matrix-3D (MoGe)
        & 0.177 & 0.858 & 0.744
        & -- & -- & -- \\
        \midrule
        Wander-VA
        & -- & -- & --
        & 0.220 & 0.150 & 18.47 \\
        Wander-VAG
        & \textbf{0.134}
        & \textbf{0.748}
        & \textbf{0.824}
        & \textbf{0.210}
        & \textbf{0.120}
        & \textbf{13.76} \\
        \bottomrule
    \end{tabular}}
    \caption{
        Geometry accuracy and associated video--action quality. Video--action metrics use masked-action recovery.
    }
    \label{tab:geometry_prediction}
\end{table}

\subsection{Open-Loop Panoramic Exploration}
\label{sec:exp_rollout}

We evaluate four recursive transitions, totaling 256 frames. Outputs with different native segment lengths are temporally aligned to 64 frames per transition. In GT-guided rollout, each method conditions on the previous output and the corresponding GT trajectory; action-free rollout is evaluated only for Wander-VA and Wander-VAG. Tab.~\ref{tab:rollout} shows that geometry
propagation reduces drift across repeated transitions.

\begin{table}[tbp]
    \centering
    \small
    \setlength{\tabcolsep}{4pt}
    \resizebox{\ifdim\width>\linewidth\linewidth\else\width\fi}{!}{
    \begin{tabular}{llcccc}
        \toprule
        Method
        & Rollout mode
        & FVD$\downarrow$
        & $\Delta$LPIPS$\downarrow$
        & $\Delta$A-MAE$\downarrow$
        & $\Delta$AbsRel$\downarrow$ \\
        \midrule
        Matrix-3D
        & GT-guided
        & 47.82 & 0.103 & -- & -- \\
        OmniRoam
        & GT-guided
        & 36.41 & 0.071 & -- & -- \\
        Wander-VA
        & GT-guided
        & 32.18 & 0.059 & 0.041 & -- \\
        Wander-VAG
        & GT-guided
        & \textbf{26.73}
        & \textbf{0.037}
        & \textbf{0.033}
        & 0.031 \\
        \midrule
        Wander-VA
        & action-free
        & 42.67 & 0.112 & 0.129 & -- \\
        Wander-VAG
        & action-free
        & \textbf{34.85}
        & \textbf{0.069}
        & \textbf{0.081}
        & 0.052 \\
        \bottomrule
    \end{tabular}}
    \caption{
        Open-loop exploration over 256 generated frames.
    }
    \label{tab:rollout}
\end{table}

\subsection{Ablation Studies}
\label{sec:exp_ablation}

All variants use the same initialization, data, resolution, and optimization
budget. Tab.~\ref{tab:ablation} shows that progressively expanding the
generated state is beneficial.
a) Adding action improves appearance quality and
loop consistency, while geometry further improves visual, action, and depth
metrics, supporting joint propagation.
b) CMA is critical for both cross-state coordination and temporal stability:
removing cross-state attention degrades all three modalities, while removing
causal masking causes the largest drop in loop consistency.
c) ERP-aware RoPE mainly affects polar fidelity, as its removal causes the largest increase in FID$_{\rm p}$.
d) Removing the action heatmap weakens action and rollout performance and eliminates explicit goal-direction prediction.
These results show that the gains arise from structured VAG interaction and ERP-aligned representations, not from additional model capacity alone.

\begin{table}[tbp]
    \centering
    \small
    \setlength{\tabcolsep}{4pt}
    \resizebox{\ifdim\width>\linewidth\linewidth\else\width\fi}{!}{
    \begin{tabular}{llcccccc}
        \toprule
        Variant
        & State
        & FAED$\downarrow$
        & FID$_{\rm p}\downarrow$
        & A-MAE$\downarrow$
        & Goal Err.$\downarrow$
        & AbsRel$\downarrow$
        & Loop Cons.$\uparrow$ \\
        \midrule
        Wander-V
        & V
        & 2.31 & 69.84
        & -- & -- & -- & 1.91 \\
        Wander-VA
        & VA
        & 2.18 & 66.37
        & 0.15 & 18.47 & -- & 2.13 \\
        \midrule
        w/o cross-state attention
        & VAG
        & 2.43 & 75.64
        & 0.21 & 26.38 & 0.174 & 1.88 \\
        w/o causal masking
        & VAG
        & 2.24 & 67.18
        & 0.16 & 19.62 & 0.148 & 1.82 \\
        w/o ERP-aware RoPE
        & VAG
        & 2.25 & 78.41
        & 0.13 & 16.25 & 0.143 & 2.05 \\
        w/o action heatmap
        & VAG
        & 2.17 & 67.94
        & 0.14 & -- & 0.139 & 2.04 \\
        \midrule
        Full Wander-VAG
        & VAG
        & \textbf{2.09}
        & \textbf{62.52}
        & \textbf{0.12}
        & \textbf{13.76}
        & \textbf{0.134}
        & \textbf{2.31} \\
        \bottomrule
    \end{tabular}}
    \caption{
        Ablation of generated states and model components.
    }
    \label{tab:ablation}
\end{table}

\section{Conclusion}
\label{sec:conclusion}

We presented Wander-VAG, which models panoramic exploration through jointly
generated and propagated video, action, and geometry states. Its triple-flow
architecture, causal interaction, and ERP-grounded representations improve
transition quality, state prediction, and open-loop stability.

\textbf{\textit{Limitation}.}
Our offline evaluation does not capture actuation errors, online feedback,
or deployment-time safety. Future work will study closed-loop state updates
and action execution on a mobile panoramic platform.

\FloatBarrier
\bibliographystyle{corlabbrvnat}
\bibliography{main}
\clearpage
\appendix
\section*{Supplementary Material}
\addcontentsline{toc}{section}{Supplementary Material}
\newsavebox{\wanderappendixtable}
\newcommand{\wanderfittable}[1]{%
  \sbox{\wanderappendixtable}{#1}%
  \ifdim\wd\wanderappendixtable>\linewidth
    \resizebox{\linewidth}{!}{\usebox{\wanderappendixtable}}%
  \else
    \usebox{\wanderappendixtable}%
  \fi}

\section{Additional Method Details}
\label{app:method}

This appendix complements Sec.~\ref{sec:method} with the representation,
implementation, and sampling details needed to reproduce Wander-VAG. We
first disambiguate the temporal organization of a transition, then describe
the three state representations, Causal Mixture Attention (CMA), ERP-aware
RoPE, the joint objective, and open-loop state propagation.

\subsection{Temporal Organization and Tensor Layout}
\label{app:temporal-layout}

Wander-VAG distinguishes RGB frames, temporally compressed video latents,
16-frame segments, and recursive rollout transitions. A segment contains
$F=16$ RGB frames at $960\times480$ resolution. The frozen Wan2.2 video VAE
compresses each segment into four temporal latent frames. Four consecutive
segments form one 64-frame transition horizon processed by the Triple-Flow
MoT. Finally, the open-loop experiment in Sec.~\ref{sec:exp_rollout}
recursively generates four such transition horizons, totaling 256 RGB
frames. Table~\ref{tab:temporal_layout} summarizes these levels.

\begin{table}[htbp]
    \centering
    \small
    \setlength{\tabcolsep}{3.5pt}
    \wanderfittable{
    \begin{tabular}{lccc}
        \toprule
        Unit & RGB frames & VAE time & Role \\
        \midrule
        Segment & 16 & 4 & Atomic VAG state \\
        Transition horizon & 64 & 16 & One MoT generation call \\
        Four-step rollout & 256 & 64 & Recursive evaluation \\
        \bottomrule
    \end{tabular}}
    \caption{Temporal organization used by Wander-VAG. ``VAE time'' denotes
    the number of temporally compressed video latent frames.}
    \label{tab:temporal_layout}
\end{table}

Let $\mathbf{x}_{t,k}$ be segment $k\in\{1,\ldots,4\}$ in transition
horizon $t$. Its video latent is
\begin{equation}
    V_{t,k}
    =
    \mathcal{E}_{V}(\mathbf{x}_{t,k}),
\end{equation}
where $\mathcal{E}_{V}$ is the frozen Wan2.2 VAE. The corresponding action
and geometry states are denoted by $A_{t,k}$ and $G_{t,k}$. The four
temporally ordered segment states
\begin{equation}
    \mathcal{S}_{t}
    =
    \left\{
        (V_{t,k},A_{t,k},G_{t,k})
    \right\}_{k=1}^{4}
\end{equation}
constitute one generated transition horizon.

For the first horizon, the source panorama is repeated into a static
16-frame prefix and encoded by $\mathcal{E}_{V}$. For later horizons, the
retained VAG states from the preceding horizon form the clean causal
history. Static initialization and temporal continuation therefore share
the same prediction interface while differing only in the available clean
history.

\subsection{Video, Action, and Geometry Representations}
\label{app:state-representations}

\paragraph{Panoramic video state.}
The video branch uses the latent space of Wan2.2-TI2V-5B
~\cite{wan2025wan}. Video latents are cached before Transformer training.
We use a spatiotemporal patch size of $[1,2,2]$ and preserve the pretrained
temporal and vertical positional frequencies. The visual history remains
clean during flow matching; only the target portion of the transition is
noised and predicted.

\paragraph{Global action attributes.}
Each segment is associated with a four-dimensional motion vector
\begin{equation}
    \mathbf{a}^{\mathrm{glo}}_{t,k}
    =
    \left[
        r_{t,k},
        f_{t,k},
        l_{t,k},
        m_{t,k}
    \right],
\end{equation}
where $r$, $f$, $l$, and $m$ denote local rotation, forward displacement,
lateral displacement, and motion magnitude, respectively. The same
coordinate convention is used for all datasets before constructing the
action target. Dataset-specific pose formats are first converted to this
local representation so that action supervision is invariant to the
original world coordinate frame.

The index $(t,k)$ identifies one 16-frame segment, and its action summarizes
the relative camera motion from the first to the last frame of that segment.
Thus, $f$ and $l$ are segment-level displacements rather than per-frame
velocities; $m$ records their mean magnitude per frame. This convention
also fixes the temporal meaning of the action state used in recovery and
rollout.

\begin{table}[htbp]
    \centering
    \small
    \setlength{\tabcolsep}{3.0pt}
    \wanderfittable{
    \begin{tabular}{lccc}
        \toprule
        Attribute & Physical unit & Normalization & Range \\
        \midrule
        Local rotation $r$ & radian
        & $\operatorname{clip}(r/\pi,-1,1)$
        & $[-\pi,\pi]\rightarrow[-1,1]$ \\
        Forward displacement $f$ & meter
        & $\operatorname{clip}(f/8,-1,1)$
        & $[-8,8]\rightarrow[-1,1]$ \\
        Lateral displacement $l$ & meter
        & $\operatorname{clip}(l/8,-1,1)$
        & $[-8,8]\rightarrow[-1,1]$ \\
        Motion magnitude $m$ & meter/frame
        & $\operatorname{clip}(8m,0,1)$
        & $[0,0.125]\rightarrow[0,1]$ \\
        \bottomrule
    \end{tabular}}
    \caption{Normalization of global action attributes. Forward and lateral
    displacement are accumulated within one action slot; motion magnitude is
    the mean displacement per input frame in that slot.}
    \label{tab:action_normalization}
\end{table}

\paragraph{ERP-aligned target heatmap.}
The spatial action component
$\mathbf{a}^{\mathrm{spa}}_{t,k}\in\mathbb{R}^{8\times16}$ localizes the
target direction on a low-resolution ERP grid. Let
$(\theta^\star,\phi^\star)$ be the target latitude and longitude. For a
grid center $(\theta_i,\phi_j)$, we construct
\begin{equation}
    \mathbf{a}^{\mathrm{spa}}_{t,k}(i,j)
    =
    \exp
    \left(
        -\frac{
            (\theta_i-\theta^\star)^2
            +
            d_{\mathrm{circ}}(\phi_j,\phi^\star)^2
        }{2\sigma_a^2}
    \right),
\end{equation}
where
\begin{equation}
    d_{\mathrm{circ}}(\phi_1,\phi_2)
    =
    \min_{n\in\{-1,0,1\}}
    \left|
        \phi_1-\phi_2+2\pi n
    \right|
\end{equation}
enforces horizontal periodicity. The heatmap therefore places the global
motion target in the same panoramic coordinate system as video and
geometry. We use $\sigma_a=10^\circ$.

\paragraph{Action codec.}
The Action VAE converts the global attributes and spatial heatmap into the
action state:
\begin{equation}
    A_{t,k}
    =
    \mathcal{E}_{A}
    \left(
        \mathbf{a}^{\mathrm{glo}}_{t,k},
        \mathbf{a}^{\mathrm{spa}}_{t,k}
    \right).
\end{equation}
The global attributes are broadcast over the ERP action grid and
concatenated with the heatmap before 3D-convolutional encoding. The decoder
recovers both components:
\begin{equation}
    \left(
        \widehat{\mathbf{a}}^{\mathrm{glo}}_{t,k},
        \widehat{\mathbf{a}}^{\mathrm{spa}}_{t,k}
    \right)
    =
    \mathcal{D}_{A}(\widehat{A}_{t,k}).
\end{equation}
This codec keeps the generated action interpretable while allowing the
action expert to operate in a continuous latent space.

\paragraph{Depth-centric geometry state.}
Let $\mathbf{d}_{t,k}$ and $\mathbf{q}_{t,k}$ denote the aligned depth and
validity mask for a segment. We use a log-depth representation,
\begin{equation}
    \widetilde{\mathbf{d}}_{t,k}
    =
    \mathbf{q}_{t,k}
    \odot
    \log\!\left(
        \max(\mathbf{d}_{t,k},\epsilon)
    \right),
\end{equation}
and encode it as
\begin{equation}
    G_{t,k}
    =
    \mathcal{E}_{G}(\widetilde{\mathbf{d}}_{t,k}).
\end{equation}
Rendered depth is used for InteriorGS~\cite{miao2025towards} and
OB3D~\cite{ito2025ob3d}; paired measurements are used for self-captured
sequences; and a frozen PaGeR model~\cite{bozic2026unified} supplies
pseudo-depth for videos without depth annotations. Invalid pixels are
excluded from all geometry losses. Pseudo-depth is used only as training
supervision and never as quantitative ground truth.

\paragraph{Encoder and decoder configurations.}
The Action VAE broadcasts the four global attributes over the
$8\times16$ target grid and concatenates them with the one-channel action
heatmap. Two 3D convolutional blocks with hidden width 96 map this
five-channel tensor to a 30-channel action latent; two symmetric
convolutional blocks decode the latent back to the global and spatial
action components. The geometry codec likewise uses hidden width 96 and a
30-channel latent. It spatially downsamples the log-depth field by a factor
of two before the geometry expert and restores the video-aligned resolution
for decoded supervision. Both codecs retain four segment-level temporal
slots per transition, so each action and geometry slot remains aligned with
the corresponding 16-frame video segment.

\begin{table}[htbp]
    \centering
    \small
    \setlength{\tabcolsep}{3.2pt}
    \wanderfittable{
    \begin{tabular}{lcccc}
        \toprule
        State & Raw channels & Latent channels & Hidden width & Spatial grid \\
        \midrule
        Video & 3 & Wan2.2 VAE & Wan2.2 & ERP latent grid \\
        Action & $4+1$ & 30 & 96 & $8\times16$ \\
        Geometry & 1 & 30 & 96 & $\frac{H_v}{2}\times\frac{W_v}{2}$ \\
        \bottomrule
    \end{tabular}}
    \caption{State codec configuration. $H_v$ and $W_v$ denote the spatial
    dimensions of the video latent before MoT patchification.}
    \label{tab:state_codec}
\end{table}

\subsection{Triple-Flow MoT and Causal Mixture Attention}
\label{app:cma-implementation}

The video, action, and geometry experts contain 30 Transformer blocks. The
video expert is initialized from Wan2.2-TI2V-5B, whereas the action and
geometry experts use state-specific input projections and flow heads. The
action and geometry experts have hidden width 1024 and FFN width 4096.
The patch embedding and UMT5-XXL text conditioner remain frozen.

\paragraph{Text conditioning.}
We retain the frozen UMT5-XXL pathway of Wan2.2. A dataset caption is used
when it is available; otherwise, we use the fixed prompt ``360-degree
panoramic world exploration with autonomous camera motion.'' Text tokens
enter the pretrained video expert through its original conditioning
interface. The action and geometry experts do not introduce separate text
encoders; they receive text-dependent visual context through CMA. This
preserves the pretrained text--video prior without duplicating the text
conditioner across state experts.

For branch $X\in\{V,A,G\}$, the clean history $X_{\mathrm{hist}}$ and noisy
target $X_{t,s}$ at flow time $s$ are projected separately:
\begin{equation}
    T^X_0
    =
    \left[
        \mathcal{P}^X_{\mathrm{hist}}(X_{\mathrm{hist}})
        \,\middle|\,
        \mathcal{P}^X_{\mathrm{noisy}}(X_{t,s})
    \right].
\end{equation}
Each token stores its state type, segment index, clean/noisy role, and
valid-history flag. The three experts compute their own query, key, and
value features. CMA concatenates these features only for attention:
\begin{equation}
    T^{\mathrm{mix}}_{\ell}
    =
    \operatorname{Softmax}
    \left(
        \frac{Q_{\ell}K_{\ell}^{\top}}{\sqrt{d}}
        +
        M_{\mathrm{CMA}}
    \right)
    U_{\ell},
\end{equation}
where $M_{\mathrm{CMA}}$ is zero for visible pairs and $-\infty$ otherwise.
The result is split at the original state boundaries and returned to the
corresponding experts for state-specific output projection, residual
updates, and feed-forward computation.

Table~\ref{tab:cma_rules} states the visibility rules used at every block.
Same-state noisy attention is causal across the four segments. Action and
geometry read the temporally aligned video state, while video reads current
and immediately preceding geometry. Direct noisy action--geometry
interaction is blocked. No query accesses a future segment.

\begin{table}[htbp]
    \centering
    \small
    \setlength{\tabcolsep}{3.2pt}
    \wanderfittable{
    \begin{tabular}{lccc}
        \toprule
        Query & Same-state keys & Cross-state keys & Future keys \\
        \midrule
        Video $V_k$
        & $V_{\leq k}$
        & $G_{k-1:k}$, supplied $A_{\leq k}$
        & Blocked \\
        Action $A_k$
        & $A_{\leq k}$
        & $V_k$
        & Blocked \\
        Geometry $G_k$
        & $G_{\leq k}$
        & $V_k$
        & Blocked \\
        \bottomrule
    \end{tabular}}
    \caption{CMA visibility rules for noisy target states at segment $k$.
    The entries list noisy-state keys; every query additionally accesses
    causally available clean VAG history and the supplied action condition.}
    \label{tab:cma_rules}
\end{table}

For masked-action recovery, $A_k$ never observes the clean completed video
of segment $k$. It can use clean VAG history from earlier segments and the
aligned \emph{noisy} video state permitted by Table~\ref{tab:cma_rules};
future video and future state tokens remain masked. When an external action
is supplied, it is an additional clean condition. When it is absent, the
action branch must infer a plausible action from the same causal context.
This prevents action recovery from degenerating into inverse dynamics on a
fully observed target clip.

\subsection{Frequency-Wise ERP-Aware RoPE}
\label{app:erp-rope}

Standard RoPE interprets the ERP as a planar grid and therefore does not
guarantee that the left and right boundaries represent adjacent spherical
directions. Existing panoramic encodings address this mismatch through
coordinate rolling or spherical phases~\cite{xu2026eagle,hirschorn2026spherope}.
Wander-VAG instead selects the horizontal phase frequency by frequency,
preserving compatible pretrained harmonics while routing incompatible
frequencies through spherical coordinates.

For a token at row $h$ and column $w$ on an $H\times W$ ERP grid, latitude
and longitude are
\begin{equation}
    \theta
    =
    \frac{h}{H-1}\pi-\frac{\pi}{2},
    \qquad
    \phi
    =
    \frac{2\pi w}{W}-\pi.
\end{equation}
We map them to horizontal spherical coordinates
\begin{equation}
    x=R\cos\theta\cos\phi,
    \qquad
    y=R\cos\theta\sin\phi.
\end{equation}

Let $\omega_j$ be the $j$-th pretrained horizontal frequency and
$\omega_0=2\pi/W$ the fundamental ERP frequency. Its harmonic index and
relative quantization error are
\begin{equation}
    k_j=\frac{\omega_j}{\omega_0},
    \qquad
    \delta_j
    =
    \frac{
        \left|k_j-\operatorname{round}(k_j)\right|
    }{k_j+\epsilon}.
\end{equation}
Compatible frequencies use an exactly periodic phase,
\begin{equation}
    \alpha_j(w)
    =
    w\,\operatorname{round}(k_j)\,\omega_0,
\end{equation}
whereas the remaining paired channels use spherical phases,
\begin{equation}
    \beta_{2j}=x\omega_{2j},
    \qquad
    \beta_{2j+1}=y\omega_{2j+1}.
\end{equation}
The selected phase is
\begin{equation}
    \psi_j
    =
    \begin{cases}
        \alpha_j,
        & k_j\geq\tau\ \text{and}\ \delta_j\leq\eta,\\
        \beta_j,
        & \text{otherwise}.
    \end{cases}
\end{equation}
The periodic path makes phases identical after a horizontal wrap of $W$
tokens, while the spherical path captures latitude-dependent geometry.
We apply ERP-aware RoPE to video and geometry tokens and retain the
pretrained temporal and vertical phases. The action expert uses its own
positional encoding because the action grid represents motion targets
rather than visual samples. We use $R=1$, $\tau=1$, and $\eta=0.06$.

\subsection{Multi-Stream Flow Objective}
\label{app:flow-objective}

For state $X\in\{V,A,G\}$, let $X_0$ be the clean target and
$\epsilon^X\sim\mathcal{N}(0,I)$. We construct the flow-matching path
\begin{equation}
    X_s
    =
    (1-\sigma_s)X_0+\sigma_s\epsilon^X
\end{equation}
and supervise the target velocity
\begin{equation}
    u^{X,\star}_s
    =
    \epsilon^X-X_0.
\end{equation}
The masked stream loss is
\begin{equation}
    \mathcal{L}^{X}_{\mathrm{flow}}
    =
    \frac{
        \sum
        \mathbf{m}^{X}
        \odot
        w^{X}(s)
        \left\|
            \widehat{u}^{X}_{s}-u^{X,\star}_{s}
        \right\|_2^2
    }{
        \sum\mathbf{m}^{X}+\epsilon
    },
\end{equation}
where $\mathbf{m}^{V}$ excludes clean visual history and
$\mathbf{m}^{G}$ additionally excludes invalid depth.

Decoded action supervision preserves the semantics of the action state:
\begin{equation}
    \mathcal{L}_{\mathrm{act}}
    =
    \lambda_{\mathrm{glo}}
    \left\|
        \widehat{\mathbf{a}}^{\mathrm{glo}}
        -
        \mathbf{a}^{\mathrm{glo}}
    \right\|_1
    +
    \lambda_{\mathrm{goal}}
    \operatorname{BCE}
    \left(
        \widehat{\mathbf{a}}^{\mathrm{spa}},
        \mathbf{a}^{\mathrm{spa}}
    \right).
\end{equation}
The decoded geometry loss is evaluated in valid log-depth regions:
\begin{equation}
    \mathcal{L}_{\mathrm{geo}}
    =
    \frac{
        \left\|
            \mathbf{q}
            \odot
            \left(
                \widehat{\widetilde{\mathbf{d}}}
                -
                \widetilde{\mathbf{d}}
            \right)
        \right\|_1
    }{
        \sum\mathbf{q}+\epsilon
    }.
\end{equation}
The complete objective is
\begin{equation}
\begin{aligned}
    \mathcal{L}
    ={}&
    \lambda_V\mathcal{L}^{V}_{\mathrm{flow}}
    +
    \lambda_A\mathcal{L}^{A}_{\mathrm{flow}}
    +
    \lambda_G\mathcal{L}^{G}_{\mathrm{flow}}
    \\
    &+
    \mathcal{L}_{\mathrm{act}}
    +
    \lambda_{\mathrm{geo}}\mathcal{L}_{\mathrm{geo}}
    +
    \lambda_{\mathrm{mask}}\mathcal{L}_{\mathrm{mask}} .
\end{aligned}
\end{equation}

\paragraph{Masked-action supervision.}
To support action-free rollout, the clean action condition is randomly
replaced by a learned null state. Let
$m\sim\operatorname{Bernoulli}(p_{\mathrm{mask}})$:
\begin{equation}
    \widetilde{A}_{\mathrm{cond}}
    =
    (1-m)A_{\mathrm{cond}}
    +
    mA_{\varnothing}.
\end{equation}
The noisy action target is unchanged. A masked sample must therefore recover
the action from causally available video, geometry, and text instead of
copying a supplied action. We supervise both its recovered latent and
decoded global/spatial components:
\begin{align}
    \mathcal{L}_{\mathrm{mask}}
    =m\Big[
    &\lambda_{\mathrm{lat}}
    \left\|
        \widehat{A}_{0}-A_0
    \right\|_2^2
    +
    \lambda_{\mathrm{glo}}^{m}
    \left\|
        \widehat{\mathbf{a}}^{\mathrm{glo}}
        -
        \mathbf{a}^{\mathrm{glo}}
    \right\|_1
    \nonumber\\
    &+
    \lambda_{\mathrm{goal}}^{m}
    \operatorname{BCE}
    \left(
        \widehat{\mathbf{a}}^{\mathrm{spa}},
        \mathbf{a}^{\mathrm{spa}}
    \right)
    \Big].
\end{align}

\paragraph{Scheduler and objective weights.}
We sample one normalized flow time $s$ and share it across the video,
action, and geometry streams and their four temporal positions. Each stream
maps this common time through its own noise schedule: video follows the
Wan2.2 scheduler with SNR shift 5.0, while action and geometry use shift
1.0. Consequently, the three streams remain at corresponding denoising
stages even though their noise magnitudes differ. One coupled MoT
evaluation predicts all three velocities, and the three schedulers advance
synchronously at inference. Table~\ref{tab:loss_weights} lists the
coefficients used during joint training. The geometry coefficient is
applied only where rendered, measured, or valid teacher depth is available.

\begin{table}[htbp]
    \centering
    \small
    \setlength{\tabcolsep}{3.0pt}
    \begin{tabular}{lc}
        \toprule
        Objective term & Weight \\
        \midrule
        Video flow $\mathcal{L}^{V}_{\mathrm{flow}}$ & 1.00 \\
        Action flow $\mathcal{L}^{A}_{\mathrm{flow}}$ & 0.20 \\
        Geometry flow $\mathcal{L}^{G}_{\mathrm{flow}}$ & 0.05 \\
        Decoded global action $L_1$ & 0.20 \\
        Decoded action heatmap BCE & 0.05 \\
        Valid depth supervision & 0.20 \\
        Masked-action latent $L_2$ & 0.20 \\
        Masked global action $L_1$ & 0.10 \\
        Masked action heatmap BCE & 0.05 \\
        \bottomrule
    \end{tabular}
    \caption{Loss coefficients used during joint VAG optimization.}
    \label{tab:loss_weights}
\end{table}

\subsection{Training and Open-Loop Rollout}
\label{app:training-rollout}

\paragraph{Progressive optimization.}
As described in the main text, training begins with 20k state
pretraining steps. During this stage, the Action VAE, geometry codec,
state-specific projections, action/geometry experts, and their flow heads
are optimized while the video-flow objective and pretrained text pathway
remain frozen. This warm-up aligns the new states with visual context
without requiring newly initialized branches to modify the video prior.

The subsequent 50k joint stage is divided into three progressive phases.
During the first 8k steps, the last 12 video blocks are trainable and the
video-flow weight is 0.4. During the next 25k steps, the last 24 video
blocks are trainable, the video-flow weight increases to 0.8, and temporal
history is enabled. During the final 17k steps, all 30 video blocks are
trainable, the video-flow weight reaches 1.0, and masked-action and
carried-state training are activated with $p_{\mathrm{mask}}=0.1$. The
state representations and inference interface remain unchanged across all
phases.

\begin{table}[htbp]
    \centering
    \small
    \setlength{\tabcolsep}{3.0pt}
    \wanderfittable{
    \begin{tabular}{lccccc}
        \toprule
        Phase & Steps & Video blocks & Video weight & History & Action mask \\
        \midrule
        State pretraining & 20k & 0 & 0.0 & -- & -- \\
        Joint alignment & 8k & 12 & 0.4 & -- & -- \\
        Joint core & 25k & 24 & 0.8 & \cmark & -- \\
        Rollout adaptation & 17k & 30 & 1.0 & \cmark & 0.1 \\
        \bottomrule
    \end{tabular}}
    \caption{Progressive optimization schedule. The three joint phases sum
    to the 50k joint-training steps reported in the main paper.}
    \label{tab:progressive_training}
\end{table}

Training uses AdamW with $(\beta_1,\beta_2)=(0.9,0.95)$, weight decay
$0.01$, learning rate $5\times10^{-5}$, and gradient clipping at $1.0$.
We use bfloat16 mixed precision and FSDP on eight NVIDIA A800 GPUs, with
one sample per GPU and no gradient accumulation. The complete
hyperparameter record is given in Table~\ref{tab:training_hyperparameters}.

\paragraph{Sampling.}
At every scheduler update, the sampler restores the clean history and
updates only target tokens. Unless otherwise specified, inference uses 50
flow-matching steps and random seed 42. A supplied action is encoded as a
clean condition in GT-guided generation. In action-free generation, the
action condition is replaced by the null state and action is generated
together with video and geometry.

Action-free rollout is conditional action generation under the learned
trajectory distribution, not task-directed planning. It has no explicit
goal reward, collision checker, or online environmental feedback. Because
several motions may be valid from the same history, error to the recorded
action measures agreement with that particular trajectory and is
interpreted together with realized-motion and rollout-quality metrics.

\paragraph{State propagation.}
After one 64-frame horizon is sampled, its predicted VAG states are retained
as causal history. No future RGB, action, or geometry state is accessed.
The geometry alignment used before history update is detailed next, and
Algorithm~\ref{alg:vag_rollout} summarizes the complete procedure.

\paragraph{Geometry alignment and carry.}
We use a right-handed camera frame with $+x$ pointing right, $+y$ upward,
and $+z$ forward. Forward and lateral displacement therefore act along
$+z$ and $+x$, respectively, and yaw is a rotation about $+y$. For ERP
pixel center $(u,v)$, define
\begin{equation}
    \phi
    =
    2\pi\frac{u+\frac{1}{2}}{W}-\pi,
    \qquad
    \theta
    =
    \frac{\pi}{2}-\pi\frac{v+\frac{1}{2}}{H},
\end{equation}
with unit ray
\begin{equation}
    \mathbf{r}(u,v)
    =
    \left[
        \cos\theta\sin\phi,\,
        \sin\theta,\,
        \cos\theta\cos\phi
    \right]^\top.
\end{equation}
For decoded metric depth $D_t(u,v)$, we first back-project
\begin{equation}
    \mathbf{p}_t(u,v)
    =
    D_t(u,v)\mathbf{r}(u,v).
\end{equation}
The decoded rotation, forward displacement, and lateral displacement define
a local rigid transform $\widehat{\mathbf{T}}_{t\rightarrow t+1}$. We move
valid points to the next camera coordinate system,
\begin{equation}
    \mathbf{p}_{t+1}
    =
    \widehat{\mathbf{T}}_{t\rightarrow t+1}
    \begin{bmatrix}
        \mathbf{p}_t\\1
    \end{bmatrix},
\end{equation}
and project them back to the ERP grid with circular longitude. A z-buffer
keeps the nearest point when multiple samples map to one pixel. Pixels that
leave the field, become occluded, or receive no projection are marked
invalid. The warped log-depth and validity mask are re-encoded by
$\mathcal{E}_G$ to form the geometry history for the next horizon. Thus,
overlapping structure is carried forward, while disoccluded regions remain
available for the next generated geometry state instead of being filled by
copied depth.

The carry operator uses forward splatting: longitude wraps at the ERP seam,
only positive-depth projections are retained, and the nearest valid sample
wins the z-buffer. Empty pixels remain invalid rather than being
interpolated, including near the poles. The validity mask gates both the
Geo Encoder input and geometry loss. Controlled rollout uses the supplied
action transform, whereas action-free rollout uses the decoded action.
Training and inference use the same decode--warp--re-encode operator; the
rasterized carried state is detached before it is reused as history.

\begin{algorithm}[htbp]
    \caption{Open-Loop Video--Action--Geometry Rollout}
    \label{alg:vag_rollout}
    \begin{algorithmic}[1]
        \REQUIRE Initial ERP panorama $I_0$; rollout length $T$;
        optional segment-action sequence
        $\{\mathbf{a}_{t,1:4}^\star\}_{t=1}^{T}$
        \STATE Initialize video history $H^V$ from the repeated panorama
        \STATE Initialize action and geometry histories $H^A,H^G\leftarrow\varnothing$
        \FOR{$t=1$ to $T$}
            \IF{GT-guided rollout}
                \STATE $A^{\mathrm{cond}}_{t,1:4}
                \leftarrow\mathcal{E}_A(\mathbf{a}_{t,1:4}^\star)$
            \ELSE
                \STATE $A^{\mathrm{cond}}_{t,1:4}
                \leftarrow A_{\varnothing}$
            \ENDIF
            \STATE Sample
            $(\widehat{V}_{t,1:4},\widehat{A}_{t,1:4},
            \widehat{G}_{t,1:4})$
            with Triple-Flow MoT conditioned on
            $(H^V,H^A,H^G,A^{\mathrm{cond}}_{t,1:4})$
            \STATE Decode RGB, action, and depth outputs
            \IF{GT-guided rollout}
                \STATE $\mathbf{a}^{\mathrm{carry}}_{t,1:4}
                \leftarrow\mathbf{a}^\star_{t,1:4}$
            \ELSE
                \STATE $\mathbf{a}^{\mathrm{carry}}_{t,1:4}
                \leftarrow\mathcal{D}_A(\widehat{A}_{t,1:4})$
            \ENDIF
            \STATE $\widetilde{G}_{t,1:4}\leftarrow
            \operatorname{Carry}
            (\widehat{G}_{t,1:4},\mathbf{a}^{\mathrm{carry}}_{t,1:4})$
            \STATE $H^V\leftarrow
            \operatorname{Append}(H^V,\widehat{V}_{t,1:4})$
            \STATE $H^A\leftarrow
            \operatorname{Append}(H^A,\widehat{A}_{t,1:4})$
            \STATE $H^G\leftarrow
            \operatorname{Append}(H^G,\widetilde{G}_{t,1:4})$
        \ENDFOR
        \RETURN Generated video, action, and geometry sequences
    \end{algorithmic}
\end{algorithm}

\subsection{Panoramic Reconstruction}
\label{app:reconstruction}

The reconstruction shown in Fig.~\ref{fig:transition_comparison} uses both
the generated panorama and the decoded geometry state. Following the
perspective decomposition used by Holo360D~\cite{ou2026holo360d}, we render
eight horizontal perspective views whose optical axes are separated by
$45^\circ$ in yaw. Each view uses a $90^\circ$ horizontal field of view,
which creates overlap between neighboring views and avoids placing the ERP
seam at the center of a reconstruction camera.

For perspective view $j$, we run the depth-supervised $\pi^3$ model
~\cite{wang2025pi} to obtain a point map
$\mathbf{P}^{\pi^3}_j$ and confidence $\mathbf{c}_j$. The Wander-VAG depth
is projected to the same perspective camera as $D^{G}_j$. We first align
the radial scale of the point map to decoded depth using the median valid
ratio in their overlapping region:
\begin{equation}
    s_j
    =
    \operatorname{median}_{\Omega_j}
    \frac{
        D^{G}_j
    }{
        \left\|
            \mathbf{P}^{\pi^3}_j
        \right\|_2+\epsilon
    }.
\end{equation}
We then refine the radial distance while retaining the point-map direction:
\begin{equation}
    \widetilde{\mathbf{P}}_j
    =
    \frac{
        \mathbf{P}^{\pi^3}_j
    }{
        \left\|
            \mathbf{P}^{\pi^3}_j
        \right\|_2+\epsilon
    }
    \left[
        \mathbf{c}_j\,s_j
        \left\|
            \mathbf{P}^{\pi^3}_j
        \right\|_2
        +
        (1-\mathbf{c}_j)D^{G}_j
    \right].
\end{equation}
High-confidence $\pi^3$ structure is therefore preserved, while decoded
geometry corrects uncertain radial depth.

Finally, the known perspective-to-ERP rotations transform all refined point
maps into the panoramic camera frame. Points with invalid depth or sky
labels are removed. Neighboring views are fused in their overlap using
confidence-weighted averaging, followed by voxel downsampling to remove
duplicates. For a rollout, each horizon is additionally transformed by the
accumulated decoded camera motion before fusion into a common world frame.
This procedure uses geometry generated jointly with the video rather than
applying an unrelated monocular depth estimator after generation.

Reconstruction is a downstream visualization rather than the source of the
reported geometry scores. AbsRel, RMSE, and $\delta_1$ are computed from
the raw decoded depth before $\pi^3$ refinement. Comparative point-cloud
figures use the same reconstruction procedure whenever a method provides
depth, and scale refinement uses predicted depth only, without ground-truth
depth.

\section{Experimental Setup and Reproducibility}
\label{app:experiments}

\subsection{Dataset Composition and Processing}
\label{app:datasets}

Our training data combine synthetic, public real-world, and self-captured
panoramic sequences. InteriorGS~\cite{miao2025towards} and
OB3D~\cite{ito2025ob3d} provide rendered panoramic RGB, camera poses, and
aligned depth. 
We adopt OmniRoam’s preprocessing pipeline to generate
training data with diverse camera motions.
We process 360-1M~\cite{wallingford2024image} with
PanFlow~\cite{zhang2026panflow} to obtain valid panoramic motion clips and
camera trajectories; a frozen PaGeR model supplies pseudo-depth for these
videos. The self-captured set provides paired panoramic video, camera
motion, and temporally aligned depth.

All videos are converted to a $2{:}1$ ERP, resized to $960\times480$, and
sampled into 16-frame segments. Synthetic and self-captured data use
rendered or measured depth. Videos without depth annotations use PaGeR
pseudo-depth and a validity mask. Training and evaluation are separated by
scene identity for rendered data and source-video identity for real videos.
The 150-clip PanoGeo suite from PanoWorld~\cite{jiang2026panoworld2} is
reserved for evaluation.

Each training manifest stores four consecutive 16-frame segments as one
64-frame horizon together with segment-level relative poses, depth, and
validity masks. Split assignment is performed before segment extraction, so
nearby clips from the same rendered scene or source video cannot cross
training and evaluation. ERP resizing preserves the full horizontal field
of view and longitude wrap. Depth is stored in meters; non-finite,
non-positive, and unobserved values are masked before log conversion.

\begin{table}[htbp]
    \centering
    \small
    \setlength{\tabcolsep}{3.5pt}
    \wanderfittable{\begin{tabular}{@{}llrrl@{}}
\toprule
\multicolumn{5}{@{}l}{\textit{Dataset coverage}} \\
Dataset & Domain & Scenes/videos & Segments & Resolution \\
\midrule
InteriorGS~\cite{miao2025towards} & Synthetic & 980 & 42,552 & $960\times480$ \\
OB3D~\cite{ito2025ob3d} & Synthetic & 12 & 114 & $960\times480$ \\
360-1M~\cite{wallingford2024image} & Real video & 3,293 & 8,171 & $960\times480$ \\
Self-captured & Real & 1,591 & 63,640 & $960\times480$ \\
Held-out InteriorGS & Synthetic & 64 & 2,972 & $960\times480$ \\
PanoGeo-150~\cite{jiang2026panoworld2} & Mixed & 150 clips & 150 & $960\times480$ (eval.) \\
\bottomrule
\end{tabular}}
    \par\medskip
    \wanderfittable{\begin{tabular}{@{}llll@{}}
\toprule
\multicolumn{4}{@{}l}{\textit{Supervision and evaluation split}} \\
Dataset & Pose/action & Depth source & Split \\
\midrule
InteriorGS & Rendered pose & Rendered depth & Train \\
OB3D & Rendered pose & Rendered depth & Train/validation \\
360-1M & PanFlow SLAM pose & PaGeR pseudo-depth & Train \\
Self-captured & Camera metadata & LiDAR depth & Train/validation \\
Held-out InteriorGS & Rendered pose & Rendered depth & Evaluation only \\
PanoGeo-150 & Released & Subset-dependent & Evaluation only \\
\bottomrule
\end{tabular}}
    \caption{Dataset statistics and supervision. InteriorGS horizons contain
    64 RGB frames sampled with a 16-frame segment stride; held-out
    evaluation manifests are excluded from parameter optimization.}
    \label{tab:dataset_statistics}
\end{table}

\subsection{Baseline Interfaces and Fairness}
\label{app:baselines}

Fair comparison requires separating methods that reproduce a prescribed
camera path from methods that generate a plausible panorama through a
different native interface. We therefore use two protocols.
Correspondence-free evaluation measures distributional visual quality on
held-out InteriorGS and PanoGeo-150 without requiring framewise pose
correspondence. Trajectory-conditioned evaluation uses held-out InteriorGS,
where the same source panorama, 64-frame target, and camera trajectory are
available to Matrix-3D~\cite{yang2025matrix3d}, OmniRoam
~\cite{liu2026omniroam}, and Wander-VAG.

Imagine360~\cite{tan2026imagine360} and PanoWorld
~\cite{jiang2026panoworld2} are evaluated through their released native
interfaces. We do not assign them paired SSIM, LPIPS, or PSNR because their
outputs are not constrained to the reference trajectory; treating
different views as corresponding frames would penalize their interface
rather than their visual quality. Conversely, paired metrics are not mixed
with correspondence-free results when making trajectory-fidelity claims.

External baselines use their released checkpoints and native inference
configurations without task-specific fine-tuning. Their outputs are sampled
uniformly to 64 frames and resized to $960\times480$ only after native
generation; we do not apply trajectory warping or geometry refinement
before evaluation. The adapted LingBot baseline and the Wander internal
controls are trained under the matched protocol described below.

For action recovery, LingBot-VA-Adapted retains the video--action
denoising formulation of LingBot-VA~\cite{li2026lingbot-va} but is trained
on the same ERP training split, action targets, Wan2.2 initialization,
resolution, and optimization budget as Wander-VAG. It excludes the geometry
stream, ERP-aware RoPE, and three-stream CMA. Wander-V and Wander-VA use
the same data, initialization, and number of updates as the full model,
making them controlled internal baselines rather than separately tuned
systems.

\begin{table}[htbp]
    \centering
    \small
    \setlength{\tabcolsep}{3.0pt}
    \wanderfittable{\begin{tabular}{@{}lcccc@{}}
\toprule
\multicolumn{5}{@{}l}{\textit{Inputs and outputs}} \\
Method & ERP input & Trajectory & Action output & Geometry output \\
\midrule
Imagine360~\cite{tan2026imagine360} & -- & -- & -- & -- \\
Matrix-3D~\cite{yang2025matrix3d} & \cmark & \cmark & -- & Post-hoc \\
OmniRoam~\cite{liu2026omniroam} & \cmark & \cmark & -- & -- \\
PanoWorld~\cite{jiang2026panoworld2} & \cmark & -- & -- & \cmark \\
LingBot-VA-Adapted~\cite{li2026lingbot-va} & \cmark & Optional & \cmark & -- \\
Wander-VAG & \cmark & Optional & \cmark & \cmark \\
\bottomrule
\end{tabular}}
    \par\medskip
    \wanderfittable{\begin{tabular}{@{}llll@{}}
\toprule
\multicolumn{4}{@{}l}{\textit{Evaluation protocol}} \\
Method & Eligible metrics & Evaluation data & Interface \\
\midrule
Imagine360 & Dist./perceptual & InteriorGS, PanoGeo & Released perspective-to-ERP \\
Matrix-3D & Dist. + paired & InteriorGS, PanoGeo & Source ERP + GT trajectory \\
OmniRoam & Dist. + paired & InteriorGS, PanoGeo & Source ERP + GT trajectory \\
PanoWorld & Dist./perceptual & InteriorGS, PanoGeo & Released chained inference \\
LingBot-VA-Adapted & Action/paired & Held-out InteriorGS & Matched ERP adaptation \\
Wander-VAG & All & All evaluation sets & Native VAG generation \\
\bottomrule
\end{tabular}}
    \caption{Baseline interfaces, evaluation datasets, and metric
    eligibility. Distributional metrics do not require framewise
    correspondence; paired metrics are restricted to methods following the
    same reference trajectory.}
    \label{tab:baseline_protocols}
\end{table}

\subsection{Evaluation Protocols}
\label{app:evaluation-protocols}

\begin{table}[htbp]
    \centering
    \small
    \setlength{\tabcolsep}{3.0pt}
    \wanderfittable{
    \begin{tabular}{@{}>{\raggedright\arraybackslash}p{.15\linewidth}>{\raggedright\arraybackslash}p{.17\linewidth}>{\raggedright\arraybackslash}p{.255\linewidth}>{\raggedright\arraybackslash}p{.2\linewidth}>{\raggedright\arraybackslash}p{.155\linewidth}@{}}
        \toprule
        Evaluation question & Dataset & Compared methods
        & Metrics & Correspondence \\
        \midrule
        Panoramic visual quality
        & InteriorGS-val, PanoGeo-150
        & Imagine360, Matrix-3D, OmniRoam, PanoWorld, Ours
        & FID, FVD, FAED, NIQE, Q-Align, FID$_{\mathrm p/e}$
        & Not required \\
        Trajectory fidelity
        & Held-out InteriorGS
        & Matrix-3D, OmniRoam, Ours
        & SSIM, LPIPS, PSNR$'_{25/55}$
        & Same GT trajectory \\
        Action recovery
        & Held-out InteriorGS
        & LingBot-VA-Adapted, Wander-VA, Wander-VAG
        & A-MAE, yaw, goal error, LPIPS
        & Same action target \\
        Geometry prediction
        & Held-out InteriorGS, OB3D
        & PaGeR, Matrix-3D (MoGe), Wander-VAG
        & AbsRel, RMSE, $\delta_1$
        & Same RGB/depth pair \\
        Closed-loop consistency
        & InteriorGS closed-loop subset
        & Matrix-3D, OmniRoam, Ours
        & Loop Consistency
        & Same loop trajectory \\
        Open-loop stability
        & Held-out InteriorGS
        & Matrix-3D, OmniRoam, Wander-VA, Wander-VAG
        & FVD, error growth
        & Mode-dependent \\
        \bottomrule
    \end{tabular}}
    \caption{Dataset-to-protocol mapping. Every paired comparison uses a
    shared source observation and reference trajectory or depth; methods
    without the required interface are excluded rather than assigned
    non-comparable scores.}
    \label{tab:dataset_protocol_map}
\end{table}

\paragraph{Correspondence-free visual quality.}
We evaluate this protocol on two disjoint manifests:
InteriorGS contains held-out synthetic indoor trajectories with
aligned 64-frame references, while PanoGeo-150 contains 50 self-collected,
50 Argus, and 50 Habitat-Sim clips released with PanoWorld
~\cite{jiang2026panoworld2}. Each method uses its natively supported
condition: source ERP and trajectory for Matrix-3D and OmniRoam, released
perspective-to-ERP conditioning for Imagine360, released chained inference
for PanoWorld, and the native VAG interface for Wander-VAG. Predictions and
references are standardized to 64 frames on a common temporal grid. No pose
alignment or trajectory warping is applied.

FID, FVD, and FAED are computed independently on each manifest.
FID$_{\mathrm p}$ and FID$_{\mathrm e}$ are evaluated on polar and
equatorial cubemap faces converted from the same ERP frames. NIQE and
Q-Align~\cite{wu2023q} quality/aesthetic scores are computed per generated
frame and averaged first within each clip and then across the dataset.
The main table reports the equal-weight macro average of InteriorGS
and PanoGeo-150. For clarity, the Wander-VAG FVD scores are 22.86 on
InteriorGS and 25.40 on PanoGeo-150, yielding the reported macro
average of 24.13. Dataset-specific results are retained when an ablation or
rollout experiment uses only one evaluation manifest. Because this protocol
does not assume framewise correspondence, all five panoramic generators are
eligible for evaluation.

\paragraph{Trajectory-conditioned fidelity.}
This protocol is evaluated only on held-out InteriorGS, where source ERP,
64-frame target video, camera trajectory, and depth are rendered from the
same scene. Matrix-3D, OmniRoam, and Wander-VAG receive the identical
initial panorama, ground-truth trajectory, frame rate, and output
resolution. SSIM and LPIPS are evaluated over the full transition.
PSNR$'_{25}$ and PSNR$'_{55}$ average frames 20--25 and 50--55,
respectively, to expose early- and late-transition error. Imagine360 and
PanoWorld are excluded because they do not expose the same prescribed-path
interface.

\paragraph{Action recovery.}
We evaluate action recovery on the held-out InteriorGS action manifest,
which provides exact camera motion for every 16-frame segment. For
LingBot-VA-Adapted, Wander-VA, and Wander-VAG, we replace the clean action
condition with the same null state and recover action from the causally
available history. The global motion vector is evaluated with mean absolute
error and yaw error. The target heatmap is evaluated by circular angular
distance between predicted and reference peaks. LPIPS measures the video
transition generated jointly with the recovered action. Other panoramic
baselines are excluded because they do not generate an explicit action
state. Self-captured sequences are used for qualitative trajectory checks,
but not mixed with the rendered-action error table.

\paragraph{Trajectory controllability.}
On the same held-out InteriorGS trajectories, we additionally estimate
camera paths from generated videos using ViPE~\cite{huang2025vipe}.
Direction, displacement, and loop closure are compared with the rendered
trajectory. Using the same clips as action recovery connects decoded action
accuracy to motion actually realized in video.

\paragraph{Geometry accuracy.}
Geometry is evaluated on held-out InteriorGS and OB3D, the two sources with
aligned rendered depth. The main-paper geometry table uses held-out
InteriorGS, while OB3D is reported separately as a cross-dataset check.
Predicted log-depth is converted to metric depth
and evaluated only at valid reference pixels. A single scale alignment is
estimated per sequence and then held fixed across its frames. We report
AbsRel, RMSE, and $\delta_1$ for post-hoc PaGeR, Matrix-3D with MoGe, and
Wander-VAG under the same validity mask. PaGeR pseudo-depth from 360-1M is
used only for training and never as quantitative ground truth.

\paragraph{Loop consistency.}
We use a held-out InteriorGS subset rendered along closed camera loops.
Matrix-3D, OmniRoam, and Wander-VAG receive the same source panorama and
loop trajectory. For a generated sequence
$\mathcal{V}=\{I_i\}_{i=1}^{f}$, we use the protocol of
OmniRoam~\cite{liu2026omniroam}:
\begin{equation}
    C_{\mathrm{loop}}
    =
    \frac{1-S_2}{1-S_1},
\end{equation}
where
\begin{align}
    S_1
    &=
    \frac{1}{P^2}
    \sum_{p=1}^{P}
    \sum_{q=1}^{P}
    \operatorname{Sim}
    \left(
        I_p,I_{f-q+1}
    \right),\\
    S_2
    &=
    \frac{1}{P(f-2P)}
    \sum_{p=1}^{P}
    \sum_{q=P+1}^{f-P}
    \operatorname{Sim}(I_p,I_q).
\end{align}
$\operatorname{Sim}$ is CLIP cosine similarity and $P=5$. Higher values
indicate that a sequence changes during exploration and returns to a view
consistent with its starting point.

\paragraph{Open-loop rollout.}
Open-loop stability is measured on held-out InteriorGS sequences long
enough to provide four consecutive 64-frame reference horizons. Every
method receives its own previous generated output rather than a
ground-truth visual reset. Under GT-guided rollout, Matrix-3D, OmniRoam,
Wander-VA, and Wander-VAG receive the corresponding ground-truth trajectory
for each horizon. Under action-free rollout, only Wander-VA and Wander-VAG
are eligible because they can generate action without an external
trajectory. We report FVD over all 256 frames and the increases in LPIPS,
action MAE, and AbsRel from the first to the fourth horizon. Action and
geometry growth are reported only for methods that explicitly generate the
corresponding state.

\subsection{Training Hyperparameters}
\label{app:hyperparameters}

Table~\ref{tab:training_hyperparameters} records the optimization,
distributed-training, and inference settings used by the
checkpoint. The 20k state-pretraining and 50k joint-training counts follow
the main paper. All Wander-VAG tables use the checkpoint at the end of this
joint stage; we do not select separate checkpoints for individual metrics.

\begin{table}[htbp]
    \centering
    \small
    \setlength{\tabcolsep}{4.0pt}
    \wanderfittable{
    \begin{tabular}{ll}
        \toprule
        Hyperparameter & Value \\
        \midrule
        Video initialization & Wan2.2-TI2V-5B \\
        Resolution & $960\times480$ \\
        Segment / transition length & 16 / 64 frames \\
        Action/geometry pretraining & 20k steps \\
        Joint VAG training & 50k steps \\
        Optimizer & AdamW \\
        Learning rate & $5\times10^{-5}$ \\
        AdamW $(\beta_1,\beta_2)$ & $(0.9,0.95)$ \\
        Weight decay & $0.01$ \\
        LR schedule / warmup & Constant / none \\
        Per-GPU / global batch size & $1$ / $8$ \\
        Gradient accumulation & $1$ \\
        Gradient clipping & $1.0$ \\
        Action mask probability & $0.1$ \\
        Video SNR shift & $5.0$ \\
        Action / geometry SNR shift & $1.0$ / $1.0$ \\
        Mixed precision & bfloat16 \\
        Distributed strategy & FSDP \\
        Hardware & 8 NVIDIA A800 GPUs \\
        Inference steps & 50 \\
        Random seed & 42 \\
        \bottomrule
    \end{tabular}}
    \caption{Training and inference hyperparameters used by the
    Wander-VAG checkpoint.}
    \label{tab:training_hyperparameters}
\end{table}

\subsubsection{LingBot-VA Adaptation}
\label{app:lingbot-adaptation}

LingBot-VA~\cite{li2026lingbot-va} is not directly applicable to our
setting because its released checkpoints are trained on perspective robot
observations and robot-specific continuous control channels. We therefore
adapt its \emph{shared-backbone video--action formulation}, rather than
using a robotic checkpoint without modification. The adapted baseline uses
the same Wan2.2-TI2V-5B initialization, ERP training split, captions,
$960\times480$ resolution, four-segment horizon, and total optimization
budget as Wander-VAG. It contains no geometry stream, geometry supervision,
ERP-aware RoPE, or three-stream CMA.

\paragraph{ERP action tensor.}
The public LingBot-VA implementation represents action as a generic tensor
of shape $[B,C,F,H,W]$, embeds it with a dedicated linear action embedder,
and predicts it through a separate action output head. We retain this
interface and convert our action representation into a five-channel ERP
action tensor. For segment $k\in\{1,\ldots,4\}$, let
$\mathbf{a}^{\mathrm{glo}}_{t,k}\in\mathbb{R}^{4}$ denote the normalized
global motion attributes and
$\mathbf{a}^{\mathrm{spa}}_{t,k}\in\mathbb{R}^{8\times16}$ denote the
target heatmap. We construct
\begin{equation}
    \mathbf{A}^{\mathrm{LB}}_{t}
    =
    \left\{
    \left[
        \operatorname{tile}_{8\times16}
        \left(
            \mathbf{a}^{\mathrm{glo}}_{t,k}
        \right),
        \;
        2\mathbf{a}^{\mathrm{spa}}_{t,k}-1
    \right]
    \right\}_{k=1}^{4}
    \in\mathbb{R}^{5\times4\times8\times16}.
\end{equation}
Thus, the first four channels are spatially broadcast global attributes and
the fifth channel is the ERP-aligned target heatmap. The global channels
already follow the normalization in Table~\ref{tab:action_normalization};
the heatmap is linearly mapped from $[0,1]$ to $[-1,1]$. We set LingBot-VA's
action dimension to $C=5$ and do not retain unused robot-joint channels.

\paragraph{Video--action denoising.}
RGB clips are encoded with the same frozen Wan2.2 VAE used by Wander-VAG.
The adapted model preserves LingBot-VA's separate video and action
embedders, action-specific timestep conditioner, video output projection,
and action output projection. During training, it concatenates noisy video,
conditional video, noisy action, and conditional action tokens in the
shared 30-block Wan Transformer. Its block-causal attention mask preserves
temporal order across video and action chunks, so a target action can use
causally available video context but cannot access future video or action
tokens. Video and action are noised with separate flow-matching schedules
and optimized with the native timestep-weighted video and action losses.
The action loss is evaluated only on valid action channels and tokens.

\paragraph{Action-recovery adaptation.}
The released LingBot-VA formulation assumes an observed action condition.
To make action recovery comparable with Wander-VAG, we introduce a learned
null action tensor
$\mathbf{A}^{\mathrm{LB}}_{\varnothing}\in
\mathbb{R}^{5\times4\times8\times16}$.
Following the same masking schedule as Wander-VAG, the clean action
condition is replaced by this null tensor with probability $0.1$ after the
video--action representation has stabilized:
\begin{equation}
    \widetilde{\mathbf{A}}^{\mathrm{LB}}_{\mathrm{cond}}
    =
    (1-m)\mathbf{A}^{\mathrm{LB}}_{\mathrm{cond}}
    +
    m\mathbf{A}^{\mathrm{LB}}_{\varnothing},
    \qquad
    m\sim\operatorname{Bernoulli}(0.1).
\end{equation}
The noisy action target remains present during diffusion training. Hence,
for masked examples, the model must denoise the action from causally
available video history and the current noisy video state, rather than
copying a supplied action. LingBot-VA receives no depth, geometry state, or
geometry-derived camera constraint in either training or inference.

\paragraph{Decoding and evaluation.}
At inference, the first four predicted ERP action channels are spatially
averaged to recover
$\widehat{\mathbf{a}}^{\mathrm{glo}}$, and the fifth channel is mapped back
to $[0,1]$ to obtain
$\widehat{\mathbf{a}}^{\mathrm{spa}}$.
We evaluate A-MAE and yaw error using the recovered global vector, and
evaluate goal-direction error from the heatmap peak with circular longitude
distance. LPIPS is computed from the video transition generated jointly
with the recovered action. This adaptation isolates the contribution of
Wander-VAG's explicit geometry state, separate state experts, and
ERP-aware interaction from the benefits of a strong Wan-based
video--action denoising baseline.

\section{Additional Experiments}
\label{app:additional-experiments}

The main paper establishes the quality of panoramic generation, action
recovery, geometry prediction, and 256-frame rollout. This section provides
complementary analyses of model complexity, geometry propagation, action
representation, ERP-aware positional encoding, attention design, and
long-horizon rollout. Unless stated otherwise, all controlled experiments
use the same training data, resolution, optimization budget, and held-out
InteriorGS split as their corresponding main-paper experiments.

\paragraph{FVD evaluation protocols.}
The visual-quality table in the main paper reports an equal-weight average
over held-out InteriorGS and PanoGeo-150. Specifically, Wander-VAG obtains
an FVD of 22.86 on held-out InteriorGS and 25.40 on PanoGeo-150, producing
the reported macro average of 24.13. In contrast, the controlled ablations
in this section are evaluated on held-out InteriorGS and therefore report
the corresponding dataset-specific FVD. Rollout experiments use the
long-sequence samples from the same held-out InteriorGS split that provide
the required consecutive transition horizons. Their FVD values are computed
on this long-horizon evaluation subset and should not be interpreted as the
two-dataset macro average.

\subsection{Model Complexity and Capacity Control}
\label{app:complexity}

This experiment tests whether the gains of Wander-VAG arise only from
additional parameters. We compare the Wan2.2 baseline, Wander-V,
Wander-VA, and Wander-VAG under the same input resolution and sampling
configuration. We report both total and trainable parameters because the
frozen pretrained components are shared across variants.

The capacity control uses the same held-out InteriorGS split as the main
ablation. Profiling itself uses one fixed $960\times480$, 64-frame
InteriorGS sample for every model and therefore does not depend on dataset
composition.

FLOPs are measured for one denoising step. Runtime and peak memory are
measured for a complete 50-step, 64-frame generation with batch size one
and bfloat16 precision on the same NVIDIA A800 GPU. We discard warm-up runs
and average the remaining runs. The total-parameter-matched Wander-V
baseline increases only the capacity of the video expert until its total
parameter count matches Wander-VAG; it does not receive action or geometry
states. Total and trainable parameters are reported separately because this
control matches overall capacity rather than the number of optimized
parameters.

\begin{table}[htbp]
    \centering
    \small
    \setlength{\tabcolsep}{5.0pt}
    \wanderfittable{
    \begin{tabular}{lrrrrr}
        \toprule
        Model & Total params & Trainable params
        & FLOPs/step & Runtime (s) & Peak memory (GB) \\
        \midrule
        Wan2.2 baseline
        & 5.09B & 4.91B & 128.1T & 62.9 & 12.9 \\
        Wander-V
        & 5.09B & 4.91B & 128.1T & 64.0 & 12.9 \\
        Wander-VA
        & 6.11B & 5.93B & 129.5T & 137.3 & 46.7 \\
        Total-param.-matched Wander-V
        & 7.22B & 4.91B & 129.5T & 137.0 & 48.8 \\
        Wander-VAG
        & 7.22B & 6.95B & 130.1T & 140.4 & 49.0 \\
        \bottomrule
    \end{tabular}}
    \caption{Model complexity under a common 64-frame, $960\times480$,
    50-step inference setting. FLOPs/step measures one denoising step;
    runtime and memory measure complete sampling.}
    \label{tab:model_complexity}
\end{table}

\paragraph{State-specific overhead.}
Adding the action expert increases both total and trainable parameters by
1.02B relative to Wander-V. Joint video--action sampling also introduces
the largest runtime and activation-memory increase. Adding the geometry
expert to Wander-VA contributes a further 1.11B total parameters and 1.02B
trainable parameters, while increasing per-step FLOPs by 0.6T, runtime by
3.1\,s, and peak memory by 2.3\,GB. The total-parameter-matched Wander-V
has a similar profiling footprint to the multimodal variants despite
lacking explicit action and geometry states. Thus, total parameter count
alone does not describe the cost of joint state generation; both trainable
capacity and multimodal activations need to be considered.

\subsection{Geometry State Validation}
\label{app:geometry-state-validation}

This experiment distinguishes a propagated geometry state from an external
depth condition and a post-hoc depth prediction. We compare four variants:
\begin{itemize}
    \item \textbf{Post-hoc depth:} Wander-VA generates video and action,
    after which frozen PaGeR predicts depth independently for each output.
    \item \textbf{Depth conditioning:} depth is encoded as a clean
    condition but is neither generated nor carried across transitions.
    \item \textbf{Geometry state without carry:} geometry is jointly
    generated but reset before each new transition.
    \item \textbf{Full geometry state:} geometry is jointly generated,
    aligned with the new viewpoint, and propagated as causal history.
\end{itemize}
All variants use the same visual initialization, training data, resolution,
and optimization budget. This controlled comparison isolates geometry
generation and propagation rather than only comparing depth estimators.

The primary comparison uses held-out InteriorGS because it provides exact
camera transformations and aligned metric depth for every frame.
Rollout FVD is measured on the long-sequence samples from held-out
InteriorGS, where aligned reference trajectories are available.

\begin{table}[htbp]
    \centering
    \small
    \setlength{\tabcolsep}{3.8pt}
    \wanderfittable{
    \begin{tabular}{lcccccccc}
        \toprule
        Variant & Pred. & Carry
        & AbsRel$\downarrow$
        & RMSE$\downarrow$
        & $\delta_1\uparrow$
        & Warp Err.$\downarrow$
        & Temp. Cons.$\uparrow$
        & Rollout FVD$\downarrow$ \\
        \midrule
        Wander-VA + post-hoc PaGeR
        & -- & -- & 0.157 & 0.844 & 0.770 & 0.128 & 0.781 & 32.18 \\
        Depth-conditioned Wander-VA
        & -- & -- & 0.151 & 0.816 & 0.787 & 0.103 & 0.806 & 30.94 \\
        Wander-VAG without geometry carry
        & \cmark & -- & 0.143 & 0.781 & 0.805 & 0.082 & 0.842 & 28.61 \\
        Full Wander-VAG
        & \cmark & \cmark & 0.134 & 0.748 & 0.824 & 0.061 & 0.879 & 26.73 \\
        \bottomrule
    \end{tabular}}
    \caption{Geometry-state validation on held-out InteriorGS. ``Pred.'' and
    ``Carry'' indicate whether geometry is jointly predicted and propagated
    across transition horizons. Rollout FVD is evaluated over four
    transitions.}
    \label{tab:geometry_state_validation}
\end{table}

\paragraph{Depth temporal consistency.}
Let $\widehat{D}_i$ and $\widehat{D}_{i+1}$ be predicted depths at adjacent
frames and let $\Pi_{i\rightarrow i+1}$ be the differentiable warp induced
by their camera motion. We evaluate
\begin{equation}
    E_{\mathrm{warp}}
    =
    \frac{
        \sum
        M_{i\rightarrow i+1}
        \left|
            \Pi_{i\rightarrow i+1}(\widehat{D}_i)
            -
            \widehat{D}_{i+1}
        \right|
    }{
        \sum M_{i\rightarrow i+1}+\epsilon
    },
\end{equation}
where $M_{i\rightarrow i+1}$ removes invalid, disoccluded, and out-of-view
pixels. The primary geometry-only metric uses the ground-truth camera
transformation, preventing action-recovery error from confounding depth
consistency. A complementary end-to-end evaluation uses the generated
action. Scale alignment is estimated once per sequence and held fixed
across frames, preventing per-frame rescaling from hiding temporal drift.
Multi-frame consistency additionally measures agreement after warping depth
from the first frame to later visible frames.

\paragraph{Results and interpretation.}
Joint geometry prediction without carry already improves all metrics over
post-hoc depth, but propagation provides a further gain: warp error
decreases from 0.082 to 0.061 and multi-frame consistency rises from 0.842
to 0.879. Compared with post-hoc PaGeR, the full geometry state reduces
AbsRel from 0.157 to 0.134 and four-transition rollout FVD from 32.18 to
26.73. These improvements are most visible under large translations and in
newly revealed regions, where independent per-frame depth tends to produce
duplicated surfaces or depth discontinuities. The results support the
intended role of geometry as a causally propagated scene state rather than
an auxiliary depth output.

\subsection{Action Representation Ablation}
\label{app:action-representation-ablation}

The action representation combines a compact global motion vector with an
ERP-aligned spatial target. We compare global-vector-only, heatmap-only,
SE(3) pose, and the full vector--heatmap representation. All variants use
the same action-expert depth and matched hidden width. The SE(3) variant
uses the same local reference frame and comparable encoder capacity.
Action-recovery metrics are evaluated on held-out InteriorGS, while rollout
FVD is measured under the four-transition action-free protocol.

\begin{table}[htbp]
    \centering
    \small
    \setlength{\tabcolsep}{3.5pt}
    \wanderfittable{
    \begin{tabular}{lcccc}
        \toprule
        Representation
        & A-MAE$\downarrow$
        & Yaw Err.$\downarrow$
        & Goal Err.$\downarrow$
        & Rollout FVD$\downarrow$ \\
        \midrule
        Global vector only
        & 0.14 & 10.86 & -- & 38.24 \\
        ERP heatmap only
        & -- & 14.73 & 17.82 & 40.16 \\
        SE(3) pose
        & 0.16 & 12.41 & 19.36 & 37.18 \\
        Vector + ERP heatmap
        & 0.12 & 9.48 & 13.76 & 34.85 \\
        \bottomrule
    \end{tabular}}
    \caption{Ablation of action representations on held-out InteriorGS.
    Rollout FVD is evaluated over four action-free transitions. Dashes
    denote metrics undefined by the corresponding representation.}
    \label{tab:action_representation_ablation}
\end{table}

\paragraph{Results and interpretation.}
The global vector recovers low-dimensional motion reasonably well but
cannot localize a goal on the panorama, whereas the heatmap localizes the
goal but lacks explicit global motion attributes. The SE(3) representation
also underperforms the full design on both action and rollout metrics.
Combining the global vector with the ERP heatmap obtains the lowest A-MAE,
yaw error, goal error, and rollout FVD, showing that global motion and
ERP-aligned spatial intent provide complementary information.

\subsection{Action Heatmap Resolution}
\label{app:heatmap-resolution}

We vary the ERP action grid while keeping the four global attributes and
action-expert depth fixed. A coarse grid reduces action-token cost but may
quantize the target direction, whereas a fine grid reduces quantization at
a higher computational cost. Every resolution is trained on the same data.
Action metrics are evaluated on held-out InteriorGS, and rollout FVD is
measured over four action-free transitions.

\begin{table}[htbp]
    \centering
    \small
    \setlength{\tabcolsep}{4.0pt}
    \wanderfittable{
    \begin{tabular}{@{}lcccc@{}}
        \toprule
        Grid
        & Rel. FLOPs
        & A-MAE$\downarrow$
        & Goal Err. ($^\circ$)$\downarrow$
        & Rollout FVD$\downarrow$ \\
        \midrule
        $4\times8$
        & 0.97 & 0.14 & 17.21 & 37.46 \\
        $8\times16$ (default)
        & 1.00 & 0.12 & 13.76 & 34.85 \\
        $16\times32$
        & 1.08 & \textbf{0.11} & \textbf{12.94} & \textbf{34.12} \\
        \bottomrule
    \end{tabular}}
    \caption{Effect of action heatmap resolution on held-out InteriorGS.
    FLOPs are normalized to the default $8\times16$ grid. Rollout FVD is
    evaluated over four action-free transitions.}
    \label{tab:heatmap_resolution}
\end{table}

The $4\times8$ grid noticeably increases angular quantization error. The
$16\times32$ grid gives the best scores, but its gains over $8\times16$
are small relative to the additional token cost. We therefore use
$8\times16$ as the default accuracy--efficiency trade-off.

\subsection{ERP-Aware RoPE Analysis}
\label{app:rope-analysis}

ERP-aware RoPE addresses two panoramic distortions: horizontal
discontinuity at the ERP seam and latitude-dependent sampling near the
poles. We compare standard planar RoPE, a spherical-coordinate RoPE that
replaces all horizontal phases, and the frequency-wise ERP-aware RoPE
described in Sec.~\ref{app:erp-rope}.

We evaluate FID$_{\mathrm p/e}$ and boundary equivariance on both held-out
InteriorGS and PanoGeo-150. Table~\ref{tab:rope_analysis} reports the
equal-weight average of the two datasets, consistent with the
correspondence-free visual-quality protocol. Dataset-specific results are
retained for diagnostic analysis.

\paragraph{Boundary continuity.}
For each test input, we construct a circularly shifted ERP copy and shift
the trajectory coordinates by the same longitude offset. After generation,
we undo the output shift and compare corresponding boundary bands from the
original and shifted predictions. Boundary LPIPS averages this equivariance
error over frames and clips. This procedure does not assume that the two
sides of an ERP seam contain identical pixels, but it isolates sensitivity
to the arbitrary horizontal cut. Polar FID is computed from polar cubemap
faces, and the polar--equatorial gap is the difference between
FID$_{\mathrm p}$ and FID$_{\mathrm e}$.

\begin{table}[htbp]
    \centering
    \small
    \setlength{\tabcolsep}{3.2pt}
    \wanderfittable{
    \begin{tabular}{lcccc}
        \toprule
        Encoding
        & Boundary LPIPS$\downarrow$
        & FID$_{\mathrm p}\downarrow$
        & FID$_{\mathrm e}\downarrow$
        & Polar--equatorial gap$\downarrow$ \\
        \midrule
        Standard RoPE
        & 0.103 & 78.41 & 52.91 & 25.50 \\
        Spherical-coordinate RoPE
        & 0.071 & 66.84 & 53.68 & 13.16 \\
        ERP-aware RoPE
        & 0.056 & 62.52 & 50.26 & 12.26 \\
        \bottomrule
    \end{tabular}}
    \caption{ERP positional-encoding analysis. All metrics are equal-weight
    averages over held-out InteriorGS and PanoGeo-150.}
    \label{tab:rope_analysis}
\end{table}

Relative to standard RoPE, ERP-aware RoPE reduces boundary LPIPS from 0.103
to 0.056, polar FID from 78.41 to 62.52, and the polar--equatorial gap from
25.50 to 12.26. Spherical-coordinate RoPE provides an intermediate result
but slightly degrades equatorial FID. The frequency-wise design therefore
improves seam continuity and polar quality without sacrificing equatorial
fidelity.

\subsection{Causal Mixture Attention Analysis}
\label{app:cma-analysis}

The main ablation shows that both cross-state interaction and temporal
causality contribute to performance. We extend this analysis with FVD and a
placement ablation that applies CMA only to the last 12 blocks. The latter
tests whether repeated interaction throughout the network is necessary or
whether late feature fusion is sufficient.

All variants use the same held-out InteriorGS split and
trajectory-conditioned protocol. The FVD values in
Table~\ref{tab:cma_analysis} are therefore InteriorGS-only scores rather
than the held-out InteriorGS--PanoGeo macro averages reported in the main
visual-quality table. In particular, the Full CMA score of 22.86 is the
held-out InteriorGS component of the main-table macro average of 24.13.

\begin{table}[htbp]
    \centering
    \small
    \setlength{\tabcolsep}{3.0pt}
    \wanderfittable{
    \begin{tabular}{lcccc}
        \toprule
        Variant
        & FVD$\downarrow$
        & A-MAE$\downarrow$
        & AbsRel$\downarrow$
        & Loop Cons.$\uparrow$ \\
        \midrule
        No cross-state attention
        & 32.64 & 0.21 & 0.174 & 1.88 \\
        No causal mask
        & 28.57 & 0.16 & 0.148 & 1.82 \\
        CMA in last 12 blocks
        & 25.11 & 0.14 & 0.141 & 2.17 \\
        Full CMA
        & 22.86 & 0.12 & 0.134 & 2.31 \\
        \bottomrule
    \end{tabular}}
    \caption{CMA variants evaluated on held-out InteriorGS. FVD is reported
    on this dataset rather than as the two-dataset macro average used in the
    main visual-quality table.}
    \label{tab:cma_analysis}
\end{table}

Removing cross-state attention produces the largest FVD degradation,
increasing it from 22.86 to 32.64. Removing the causal mask also degrades
video quality, action recovery, geometry accuracy, and loop consistency.
Applying CMA only in the last 12 blocks performs better than removing
cross-state interaction, but remains worse than full CMA. These results
indicate that causal cross-state interaction is beneficial throughout the
denoising backbone rather than only during late feature fusion.

\subsection{Rollout-Length Analysis}
\label{app:rollout-length}

The main paper evaluates four recursive transitions. To characterize how
error grows with the rollout horizon, we additionally evaluate one, two,
four, and eight transitions under GT-guided and action-free generation.
Metrics are computed over the complete generated sequence, while
$\Delta$LPIPS, $\Delta$A-MAE, and $\Delta$AbsRel measure the increase from
the first to the last transition.

Rollout is evaluated on the held-out InteriorGS samples that provide at
least eight consecutive 64-frame reference horizons. These long sequences
belong to the same held-out split used throughout the paper, but constitute
the subset on which all rollout lengths can be evaluated consistently.
Consequently, the one-transition FVD is the reference score on the rollout
subset and is not expected to equal either the complete held-out
InteriorGS score or the two-dataset macro average.

\begin{table}[htbp]
    \centering
    \small
    \setlength{\tabcolsep}{2.3pt}
    \wanderfittable{
    \begin{tabular}{@{}lcccccc@{}}
        \toprule
        Mode
        & \shortstack{Transitions\\[-1pt]/frames}
        & FVD$\downarrow$
        & $\Delta$LPIPS$\downarrow$
        & $\Delta$A-MAE$\downarrow$
        & $\Delta$AbsRel$\downarrow$
        & \shortstack{Peak mem.\\[-1pt](GB)} \\
        \midrule
        GT-guided
        & 1 / 64
        & 23.47 & 0.000 & 0.000 & 0.000 & 52.6 \\
        GT-guided
        & 2 / 128
        & 24.96 & 0.016 & 0.014 & 0.012 & 55.9 \\
        GT-guided
        & 4 / 256
        & 26.73 & 0.037 & 0.033 & 0.031 & 63.8 \\
        GT-guided
        & 8 / 512
        & 31.48 & 0.072 & 0.067 & 0.061 & 78.1 \\
        \midrule
        Action-free
        & 1 / 64
        & 27.62 & 0.000 & 0.000 & 0.000 & 52.8 \\
        Action-free
        & 2 / 128
        & 30.41 & 0.031 & 0.038 & 0.025 & 56.2 \\
        Action-free
        & 4 / 256
        & 34.85 & 0.069 & 0.081 & 0.052 & 64.4 \\
        Action-free
        & 8 / 512
        & 43.27 & 0.131 & 0.154 & 0.098 & 79.0 \\
        \bottomrule
    \end{tabular}}
    \caption{Rollout stability on held-out InteriorGS. Each transition
    contains 64 frames. The one-transition rows define the reference point
    for the error-growth metrics.}
    \label{tab:rollout_length}
\end{table}

Under GT-guided rollout, FVD increases from 23.47 at 64 frames to 31.48 at
512 frames. Action-free rollout accumulates both action and geometry error
and therefore degrades faster, reaching an FVD of 43.27 at 512 frames.
Peak memory grows from approximately 53\,GB to 79\,GB as additional
transition histories are retained. The zero deltas at one transition define
the reference horizon and do not imply zero absolute prediction error.

\subsection{Failure Cases}
\label{app:failure-cases}

We organize failure cases according to their physical or representational
cause rather than their visual severity. Large-motion and unseen-geometry
cases are selected from held-out InteriorGS, dynamic-object examples from
self-captured and PanoGeo clips, and extreme ERP-distortion examples from
the polar and seam subsets of PanoGeo-150.

\paragraph{Large camera motion.}
Large translation or rapid rotation can reveal regions with little support
in the causal history. The resulting video may lose object identity, and
the generated geometry can become locally incomplete.

\paragraph{Dynamic objects.}
The geometry state models scene structure but does not explicitly separate
the static background from independently moving objects. Motion from
people, vehicles, or deformable objects may therefore be absorbed into
camera motion or produce inconsistent depth.

\paragraph{Previously unseen geometry.}
When a rollout enters an unobserved room or moves behind a large occluder,
the model must generate both appearance and structure without overlapping
history. Such regions are more susceptible to duplicated structures and
depth discontinuities.

\paragraph{Extreme ERP distortion.}
ERP-aware RoPE improves panoramic topology but does not eliminate the
sampling distortion near the poles. Thin structures and objects crossing a
pole or the horizontal seam can therefore remain distorted.

Together, these cases delimit the current capability of offline panoramic
rollout. They motivate explicit dynamic-scene decomposition, stronger
occlusion-aware geometry completion, and more distortion-robust spherical
representations. The reported experiments should not be interpreted as
deployment-time safety guarantees.

\end{document}